\pdfoutput=1
\documentclass{article}

 \usepackage[main, final]{neurips_2026}

\usepackage{hyperref}
\usepackage{url}

\usepackage{wrapfig}
\usepackage{caption}

\usepackage[utf8]{inputenc}
\usepackage[T1]{fontenc}
\usepackage{amsmath,amsfonts}
\usepackage{graphicx}
\usepackage{booktabs,multirow,multicol,colortbl}
\usepackage{tabularx,array,longtable}
\usepackage{nicefrac,microtype}
\usepackage[table]{xcolor}
\usepackage{float}
\usepackage{algorithm,algorithmic}
\usepackage{subcaption}
\usepackage{placeins}
\usepackage{hyperref}
\usepackage{url}

\definecolor{propolavender}{RGB}{232,230,248}

\newcommand{\meanstd}[2]{%
    $#1$\raisebox{-0.05ex}{\scriptsize$\pm#2$}%
}

\newcommand{\meanstdu}[2]{%
    $\underline{#1}$\raisebox{-0.05ex}{\scriptsize$\pm#2$}%
}

\newcommand{\meanstdb}[2]{%
    $\mathbf{#1}$\raisebox{-0.05ex}{\scriptsize$\mathbf{\pm#2}$}%
}
\definecolor{mutedgreen}{RGB}{45,145,95}
\definecolor{mutedred}{RGB}{185,85,85}

\definecolor{premiumgreen}{HTML}{A3D8C3}
\hypersetup{
    colorlinks=true,
    linkcolor={red!50!black},
    citecolor={blue!50!black},
    urlcolor={blue!80!black}
}
\usepackage{algorithm}
\usepackage{algorithmic}

\usepackage{geometry}
\usepackage{booktabs}
\usepackage{tabularx}
\usepackage{array}
\usepackage{longtable}
\usepackage{array}

\usepackage{subcaption}

\title{Beyond Outcome: Trajectory-Driven Prompt Optimization via Multi-Dimensional Rewards}

\author{%
\textbf{Zhixiang Liang$^{1,2,3}$\thanks{Equal contribution.} \quad
Yixiang Huang$^{1}$\footnotemark[1] \quad
Chenjing Cai$^{1}$\thanks{Corresponding authors.} \quad
Hao Wu$^{1}$}\\
\textbf{Peihang Liu$^{1}$ \quad Qi Liu$^{1,4}$ \quad
Qiqi Zhong$^{1,5}$ \quad Jiuchong Gao$^{1}$\footnotemark[2]}\\
\textbf{Jinghua Hao$^{1}$ \quad Renqing He$^{1}$}\\[0.3em]
{\small $^{1}$Meituan \quad
$^{2}$School of Artificial Intelligence, University of Chinese Academy of Sciences} \\
{\small $^{3}$Beijing Key Lab of Molecular Imaging Technology Research and Translation,} \\
{\small CAS Key Lab of Molecular Imaging, CASIA \quad
$^{4}$Peking University \quad
$^{5}$UIBE
}\\[0.2em]
\texttt{liangzhixiang2025@ia.ac.cn}\\
\texttt{\{huangyixiang03, caichenjing, gaojiuchong\}@meituan.com}
}

\begin{document}

\maketitle

\begin{abstract}
Automatic Prompt Optimization (APO) aims to improve the capabilities of Large
Language Models (LLMs), yet existing methods remain limited by their
result-oriented nature. Training-free approaches often converge to suboptimal
prompts, while training-based methods suffer from reward sparsity and lack supervision of the optimization process. More importantly,
both paradigms focus on obtaining the final prompt rather than learning the
prompt optimization process itself. To address this limitation, we propose
\textbf{ProPO}, a trajectory-driven \textbf{Pro}cess learning framework for
\textbf{P}rompt \textbf{O}ptimization guided by multi-dimensional composite
rewards. Specifically, ProPO introduces a historical trajectory reflection
mechanism that leverages successful and failed optimization experiences for
effective exploration. Concurrently, we adopt adaptive rubric rewards to
provide fine-grained supervision and alleviate reward sparsity. More
importantly, we design a novel Process Logic Reward that explicitly supervises
the consistency of the optimization process. Extensive experiments demonstrate
that ProPO, integrated with GRPO, establishes new state-of-the-art performance.
Notably, ProPO achieves a remarkable \textbf{71.11\%} accuracy on the highly
complex AIME-2026 task and an absolute gain of \textbf{+25.70\%} over the
zero-shot baseline on Subjectivity Classification (Subj). Furthermore,
empirical analyses reveal that our multi-dimensional reward mechanism provides
finer-grained and denser supervision signals, enabling the model to learn the
prompt optimization process itself and generate higher-quality prompts.
\end{abstract}

\section{Introduction}
\label{sec:introduction}

LLMs have demonstrated unprecedented capabilities across diverse domains, including natural language processing, complex reasoning, and multi-agent systems \cite{wang2023promptagent,xi2026agentprm,huang2026think,cemri2026adaevolve}. However, their performance on downstream tasks is notoriously sensitive to the input prompts. To alleviate the substantial labor costs of manual trial-and-error, Automatic Prompt Optimization (APO) has emerged to efficiently automate the prompt rewriting process.

\begin{figure}[t]
\centering
\includegraphics[width=0.95\textwidth]{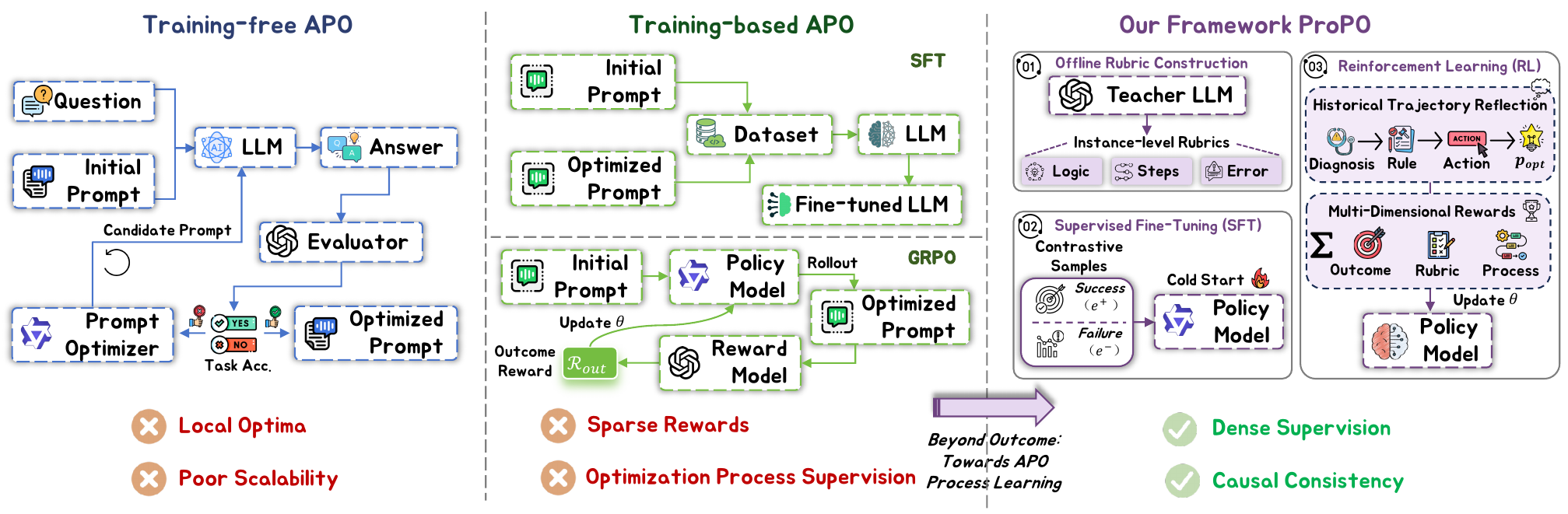}

\caption{\textbf{Result-Oriented vs. Process-Oriented APO.}
Existing APO paradigms face limitations:
(Left) Training-free approaches can encounter local optima and scalability limitations during prompt search;
(Middle) training-based RL methods can suffer from sparse rewards and insufficient supervision of the optimization process.
(Right) ProPO aims to learn the prompt optimization process through three stages:
(1) offline rubric construction establishes instance-level criteria for semantic supervision;
(2) SFT provides a cold start from successful and failed execution trajectories;
and (3) RL combines trajectory reflection with multi-dimensional rewards (Outcome + Rubric + Process), alleviating reward sparsity and providing explicit supervision over the prompt optimization process.}
\label{fig:motivation}
\end{figure}

Early APO explorations primarily conceptualized the LLM itself as an optimizer searching within a discrete text space \cite{agarwal2024promptwizard,fernando2023promptbreeder,liang2026generalizable}.For instance, Automatic Prompt Engineer (APE) \cite{zhou2022large} utilizes LLMs as both proposers and scorers to filter candidate prompts. To navigate the vast discrete search space more efficiently, subsequent research introduced textual gradients \cite{pryzant2023automatic,yuksekgonul2024textgrad} or evolutionary algorithms \cite{tong2025evoprompt,agrawal2025gepa} to guide prompt updates through crossover and mutation mechanisms. Despite their success, training-free APO methods frequently become trapped in local optima as task complexity scales. To overcome this, recent efforts have introduced Reinforcement Learning (RL) to train policy models to automatically acquire optimization capabilities via environmental rewards \cite{deng2022rlprompt,kong2024prewrite,batorski2025prl} .However, these training-based methods are severely plagued by reward sparsity \cite{kwon2024stableprompt,liu2025prompt}. More fundamentally, a critical blind spot persists across all existing APO paradigms: they are predominantly \textit{result-oriented}. They focus primarily on acquiring the optimal prompt for a specific dataset, with limited attention to the intrinsic \textit{process} of how such optimal prompts are derived.
Figure~\ref{fig:motivation} illustrates this fundamental distinction: existing training-free and training-based methods suffer from local optima and sparse rewards, whereas our proposed process-oriented framework learns the optimization process itself through trajectory-driven reflection and multi-dimensional rewards.

To bridge this fundamental gap, we propose \textbf{ProPO}, a trajectory-driven \textbf{Pro}cess learning framework for \textbf{P}rompt \textbf{O}ptimization guided by multi-dimensional composite rewards. This framework orchestrates a shift from merely searching for optimal prompts to explicitly learning the optimization process itself. During the RL exploration phase, we introduce a historical trajectory reflection mechanism. By adaptively sampling the complete reasoning chains of both positive and negative samples within the agent environment, we provide the policy model with high-quality contrastive feedback for self-reflection. To effectively mitigate reward sparsity, we devise an LLM-as-a-Judge Adaptive Rubric Reward. This mechanism imposes instance-level constraints, adaptively performing fine-grained semantic evaluations of candidate prompts. Crucially, to ensure logical consistency during the optimization process, we design a Process Logic Reward. This enforces the policy model to generate a structured Chain-of-Thought (CoT) that encompasses error diagnosis, rule summarization, and action execution, and jointly inspects its causal coherence. Process rewards are granted only when the reflective logic is flawlessly consistent, thereby genuinely internalizing the prompt optimization process within the model.

In summary, the main contributions of this paper are three-fold:
\begin{itemize}
    \item \textbf{A Novel Process-Oriented Framework:} We propose a trajectory-driven process learning framework for prompt optimization guided by multi-dimensional composite rewards. This initiates a fundamental paradigm shift in APO, breaking away from traditional result-oriented searches toward explicitly learning the underlying prompt optimization process.
    \item \textbf{Contrastive Reflection \& Adaptive Rubrics:} We introduce a reflection mechanism based on historical trajectories coupled with an Adaptive Rubric Reward. By utilizing the reasoning trajectories of positive and negative samples as contrastive feedback, we overcome the stagnation caused by isolated reflection. Furthermore, the instance-level adaptive rubrics provide fine-grained evaluations, fundamentally alleviating reward sparsity in RL training.
    \item \textbf{Process Logic Reward:} We design a Process Logic Reward specifically tailored for prompt reflection trajectories. By conducting rigorous causal consistency checks on the structured CoT generated by the policy model, we enhance logical rigor and enable the model to better internalize the optimization methodology.
\end{itemize}

\section{Related Work}
\label{sec:related_work}

\subsection{Automatic Prompt Optimization}
APO has demonstrated immense potential in exploring the capability boundaries of LLMs \cite{ramnath2025systematic,zhang2024sprig,yu2025sipdo,trivedi2025align}. However, efficiently discovering optimal prompts remains a critical challenge. In recent years, APO methodologies have generally diverged into two primary paradigms: training-free and training-based approaches. Training-free methods iteratively refine prompts through rich natural language feedback, primarily utilizing textual gradients \cite{pryzant2023automatic,yuksekgonul2024textgrad}, evolutionary and genetic algorithms \cite{tong2025evoprompt,agrawal2025gepa}, or historical reasoning trajectories \cite{cheng2024trace,xiang2025self,liang2026generalizable}. Nevertheless, as downstream tasks scale in complexity, training-free methods inevitably struggle to yield optimal prompts relying solely on sparse textual feedback. Conversely, training-based methods aim to endow models with the intrinsic capability to generate or rewrite prompts. These approaches typically employ RL \cite{kong2024prewrite,kwon2024stableprompt,liu2025prompt,batorski2025prl,sun2023query} to train a prompt optimizer based on online reward signals from downstream tasks. However, current training-based methods predominantly rely on outcome-based or format-based rewards, making them highly susceptible to reward hacking. More fundamentally, all existing APO paradigms focus predominantly on acquiring a high-quality prompt, with limited attention to the underlying \textit{process} required to derive it. In contrast, our trajectory-driven framework explicitly learns the optimization methodology itself through historical trajectory reflection and multi-dimensional reward supervision.

\subsection{Reinforcement Learning for LLMs}
RL has been proven to significantly enhance LLMs, particularly in human alignment and complex reasoning capabilities \cite{zhang2025survey,liu2026llm,xie2025logic,wei2025swe}. Early RL paradigms for LLMs were dominated by PPO \cite{schulman2017proximal}, which suffers from exorbitant training costs and memory overhead. Consequently, DPO \cite{rafailov2023direct} was proposed, drastically reducing VRAM requirements via a cross-entropy loss on offline static data, albeit at the cost of sacrificing the model's online trial-and-error exploration capabilities in complex tasks. To address these limitations, GRPO \cite{shao2024deepseekmath} achieved a breakthrough by eliminating the need for a parameter-heavy value network while preserving robust online exploration capabilities. Building upon GRPO, researchers have continuously explored more stable and efficient RL variants \cite{zhao2025geometric,yang2025dcpo,she2025dupo,yu2025dapo,zheng2025group,liu2026gdpo}.
Our framework extends this by integrating multi-dimensional rewards that jointly supervise outcome, semantic alignment, and process logic.

\section{Methodology}
\label{sec:methodology}

\subsection{Problem Formulation}
Given a frozen target LLM denoted as $\mathcal{M}_{\text{target}}$ and a task-specific dataset $\mathcal{D} = \{(x_i, y_i)\}_{i=1}^N$ comprising $N$ samples (where $x_i$ represents the input query and $y_i$ is the corresponding ground-truth label), we aim to learn a parameterized policy $\pi_\theta$. This policy is trained to rewrite a human-crafted initial prompt $p_{\text{init}}$ into an optimized prompt $p_{\text{opt}}$, thereby maximizing the overall expected task performance of $\mathcal{M}_{\text{target}}$ over the task distribution. The optimization objective is formalized as:
\begin{equation}
    p_{\text{opt}} = \arg\max_{p \in \mathcal{P}} \mathbb{E}_{(x,y)\sim \mathcal{D}} \left[ \mathbb{1} \big( \mathcal{M}_{\text{target}}([p ; x]) = y \big) \right]
\end{equation}
where $[\cdot ; \cdot]$ denotes the sequence concatenation of the prompt and the input, and $\mathbb{1}(\cdot)$ is the indicator function. To efficiently achieve this objective and overcome the cold-start dilemma, we decouple the optimization paradigm into a progressive training pipeline comprising offline data preparation, supervised fine-tuning, and reinforcement learning with richer supervision signals.

\subsection{Training Pipeline}
\label{sec:training_pipeline}

\begin{figure*}[!htbp]
  \centering
  \includegraphics[width=0.95\textwidth]{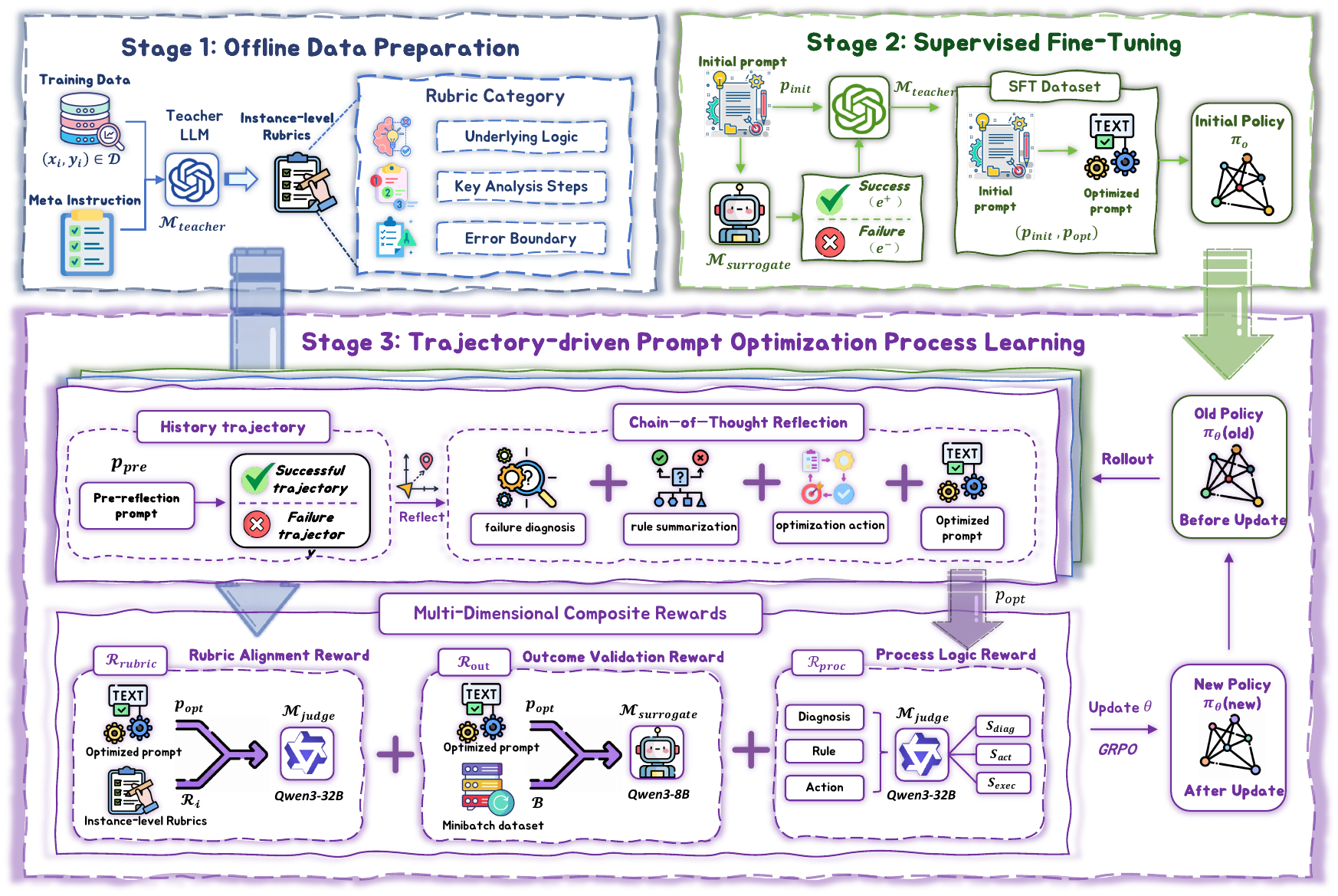}
  \caption{Overview of our trajectory-driven prompt optimization framework. The pipeline operates through three stages: (1) \textit{Offline data preparation} utilizes a teacher model to generate SFT data and distill instance-level evaluation criteria; (2) \textit{Supervised fine-tuning} endows the policy model with foundational rewriting capabilities;(3) \textit{Reinforcement learning} optimizes the policy via GRPO with multi-dimensional rewards, providing richer supervision over the prompt optimization process.}
  \label{fig:framework}
\end{figure*}

Our framework organizes prompt optimization into a three-stage learning pipeline.
First, offline data preparation constructs SFT data and instance-level rubrics
from execution trajectories. Second, supervised fine-tuning equips the policy
with foundational prompt rewriting capabilities. Finally, reinforcement learning
further optimizes the policy through historical trajectory reflection and
multi-dimensional reward supervision, enabling explicit learning of the prompt
optimization process.

\subsubsection{Phase 1: Offline Data Preparation}
To construct training resources, we employ GPT-4.1 as a teacher model for offline data preparation. This phase encompasses two components: the generation of supervised fine-tuning (SFT) data and the construction of evaluation rubrics. To construct the SFT data, we first evaluate initial prompts on the target model to collect contrastive trajectories of execution successes ($e^+$) and failures ($e^-$). These contrastive trajectories are provided as feedback to GPT-4.1, guiding it to diagnose the root causes of failures and synthesize optimized prompts $p_{\text{opt}}$. This process yields the instruction-tuning dataset $\mathcal{D}_{\text{SFT}} = \{\langle p_{\text{init}}^{(j)}, p_{\text{opt}}^{(j)} \rangle\}_{j=1}^M$. Concurrently, to mitigate reward sparsity in the subsequent reinforcement learning phase, the teacher model analyzes the task characteristics of each sample to generate an instance-level evaluation rubric set $\mathcal{R}_i$. Categorized into underlying essential logic, key analytical steps, and strict error boundaries, these rubrics serve as dense supervision signals to ensure that optimized prompts strictly adhere to semantic constraints (detailed in Appendix \ref{appendix:rubrics}).

\subsubsection{Phase 2: Supervised Fine-Tuning }
Initializing reinforcement learning from scratch with sparse outcome-based rewards suffers from extremely low sample efficiency. Therefore, utilizing the curated dataset $\mathcal{D}_{\text{SFT}}$, we train the policy model $\pi_\theta$ to inject foundational rewriting prior knowledge. This is achieved by minimizing the negative log-likelihood loss over the autoregressive generation of optimal prompts:
\begin{equation}
    \mathcal{L}_{\text{SFT}}(\theta) = - \mathbb{E}_{(p_{\text{init}}, p_{\text{opt}}) \sim \mathcal{D}_{\text{SFT}}} \left[ \sum_{t=1}^{|p_{\text{opt}}|} \log \pi_\theta \big( w_t \mid w_{<t}, p_{\text{init}} \big) \right]
\end{equation}
This initialization drastically reduces the difficulty of discovering high-quality prompts, establishing a solid foundation for the subsequent reinforcement learning phase.

\subsubsection{Phase 3: Reinforcement Learning Exploration}
Following the SFT phase, we introduce an interactive, feedback-driven stage based on the Group Relative Policy Optimization (GRPO) algorithm to achieve iterative policy evolution. During this phase, the model employs a historical trajectory-based reflection mechanism (detailed in Section \ref{sec:reflection}) to adaptively sample and generate structured reasoning trajectories based on environmental interactions. These trajectories are then rigorously evaluated by a multi-dimensional composite reward function (detailed in Section \ref{sec:rewards}), which integrates outcome validation, alignment with the offline-constructed rubrics, and process logic verification. The policy is updated by maximizing a clipped surrogate objective, regularized by the KL divergence from the SFT reference model $\pi_{\text{ref}}$:
\begin{equation}
    \mathcal{L_\text{GRPO}}(\theta) = \mathbb{E} \left[ \frac{1}{K} \sum_{k=1}^K \Big( \min \big( \rho_k A_k, \text{clip}(\rho_k, 1-\epsilon, 1+\epsilon) A_k \big) - \beta \mathbb{D}_{\text{KL}}(\pi_\theta \| \pi_{\text{ref}}) \Big) \right]
\end{equation}
where $A_k$ denotes the intra-group relative advantage. Driven entirely by explicit process logic and dense multi-dimensional supervision, this mechanism ensures stable policy exploration.

\subsection{Historical Trajectory-based Reflection Mechanism}
\label{sec:reflection}
To enable the model to generate better prompts, we design a reflection mechanism
rooted in optimization trajectories. Relying on self-reflection without empirical
grounding often leads to superficial modifications. Therefore, we incorporate
trial-and-error feedback into the reasoning loop.

Given a task context $c$, the policy $\pi_\theta$ first outputs an initial version
of the prompt. We then conduct exploratory trials within a Surrogate Execution
Environment (e.g., Qwen3-8B \citep{yang2025qwen3}) to capture empirical execution
successes ($e^+$) and failures ($e^-$). Conditioned on the historical prompt and
this contrastive environmental feedback, the policy model $\pi_\theta$
sequentially deduces a structured CoT. This deduction process explicitly
formulates a failure diagnosis ($d$), a rule summarization ($r$), and an
optimization action ($a$), ultimately outputting the refined prompt
$p_{\text{opt}}$.

We define this complete, structured reasoning trajectory as a sequence tuple $\tau$:
\begin{equation}
    \tau = \big( \underbrace{d, r, a}_{\text{CoT}}, \, p_{\text{opt}} \big)
\end{equation}
The meta-prompts utilized to guide this generation and subsequent
reflection process are detailed in Appendix
\ref{appendix:prompt_templates}. This trajectory exposes the model's
reasoning steps for subsequent verification.

\subsection{Multi-Dimensional Reward Formulation}
\label{sec:rewards}
Traditional outcome-based reward signals are often excessively sparse, struggling to guide the model in learning complex reflection logic and processes over long sequences. To address this, we propose a multi-dimensional composite reward mechanism $\mathcal{R}(\tau)$ that decouples downstream execution performance, semantic constraint adherence, and the logical rigor of the deduction process. This provides denser and more structured feedback signals for policy optimization.

\textbf{Outcome Validation Reward ($\mathcal{R}_{\text{out}}$):} This component measures the objective effectiveness of the optimized instruction. We deploy the prompt $p_{\text{opt}}$ within the surrogate execution environment $\mathcal{M}_{\text{surrogate}}$ and compute its expected accuracy over a sampled mini-batch validation set $\mathcal{B}$:
\begin{equation}
    \mathcal{R}_{\text{out}}(p_{\text{opt}}) = \frac{1}{|\mathcal{B}|} \sum_{(x_j, y_j) \in \mathcal{B}} \text{Eval}\big(\mathcal{M}_{\text{surrogate}}([p_{\text{opt}} ; x_j]), y_j\big)
\end{equation}

\textbf{Adaptive Rubric Reward ($\mathcal{R}_{\text{rubric}}$):} To evaluate prompt quality while ensuring that $p_{\text{opt}}$ does not deviate from the original task intent at the semantic level, we employ a larger parameter model (e.g., Qwen3-32B \citep{yang2025qwen3}) as the evaluator $\mathcal{M}_{\text{judge}}$. This model scores the matching degree between $p_{\text{opt}}$ and the offline-constructed instance-level tailored rubrics $\mathcal{R}_i$, normalizing the output:
\begin{equation}
    \mathcal{R}_{\text{rubric}}(p_{\text{opt}}) = \mathcal{M}_{\text{judge}}(p_{\text{opt}}, \mathcal{R}_i) \in [0, 1]
\end{equation}

\textbf{Process Logic Reward ($\mathcal{R}_{\text{proc}}$):} To enable the model to explicitly learn \textit{how} to acquire high-quality prompts, we design a Process Logic Reward that supervises the prompt optimization process by evaluating the logical consistency of the optimization trajectory
$\tau$. Utilizing the larger parameter model, we discretize the inspection dimensions into three binary indicator variables: $s_{\text{diag}} \in \{0,1\}$ evaluates whether the error diagnosis $d$ accurately attributes the core essence of the negative sample failures; $s_{\text{act}} \in \{0,1\}$ verifies whether the optimization action $a$ effectively eliminates the diagnosed defects; and $s_{\text{exec}} \in \{0,1\}$ determines whether $p_{\text{opt}}$ practically executes the requirements of action $a$. The process reward is activated only when the aforementioned reasoning chain forms a closed logical loop:
\begin{equation}
    \mathcal{R}_{\text{proc}}(\tau) = \mathbb{1}(s_{\text{diag}}=1) \cdot \mathbb{1}(s_{\text{act}}=1) \cdot \mathbb{1}(s_{\text{exec}}=1)
\end{equation}

Ultimately, the overall scalar reward for trajectory $\tau$ is composed of the superposition of signals from these three dimensions, seamlessly balancing outcome accuracy with process rationality:
\begin{equation}
    \mathcal{R}_{\text{total}}(\tau) = \mathcal{R}_{\text{out}}(p_{\text{opt}}) + \mathcal{R}_{\text{rubric}}(p_{\text{opt}}) + \mathcal{R}_{\text{proc}}(\tau)
\end{equation}

The complete algorithmic procedure, detailing the trajectory-driven prompt optimization process across its three stages, is provided in Appendix \ref{appendix:algorithm}.

\section{Experiments}
\label{sec:experiments}

We evaluate ProPO on benchmarks covering classification, mathematical reasoning, and instruction following. We compare against representative methods and conduct ablation studies to analyze explicit supervision over the prompt optimization process and multi-dimensional rewards.

\subsection{Experimental Setup}
\label{subsec:setup}

\paragraph{Datasets}
To thoroughly assess prompt quality and robustness, we employ six mainstream public benchmarks categorized into three core dimensions: (1) \textit{Classification tasks} (SST-5 \cite{socher2013recursive}, Subj \cite{pang2004sentimental}, TREC \cite{voorhees2000building}) to examine strict output formatting and semantic boundary constraints; (2) \textit{Mathematical reasoning tasks} (AIME-2026 \cite{aime26}, LiveBench-Math \cite{white2024livebench}, abbreviated as LBench in the experimental tables) to evaluate the elicitation of deep CoT logic; and (3) \textit{Instruction-following tasks} (IFBench \cite{pyatkin2025generalizing}) to test precise control over multiple complex, long-context constraints.

\paragraph{Implementation Details}
We designate Qwen3-8B-Instruct as the core policy model (Actor) to execute prompt optimization, while the equivalently scaled Qwen3-8B serves as the surrogate execution model to provide empirical feedback. The training pipeline consists of a SFT initialization phase to inject rewriting priors, followed by RL exploration via the GRPO algorithm. Comprehensive implementation details, including Low-Rank Adaptation \cite{hu2022lora} (LoRA) configurations, RL hyperparameters, and hardware setups, are provided in Appendix \ref{appendix:implementation_details}.

\paragraph{Baselines}
We horizontally compare our method against foundational baselines and state-of-the-art (SOTA) automatic prompt optimization approaches. The specific baselines include: (1) \textbf{Zero-shot Baseline}: The performance of original, unoptimized prompts; (2) \textbf{SFT}: Prompts generated by the policy model after only supervised fine-tuning; (3) \textbf{GRPO}: A baseline utilizing the standard GRPO algorithm but lacking multi-dimensional reward constraints; and (4) \textbf{Mainstream APO methods}: Including TextGrad, SPO, Trace, GEPA, StablePrompt,and PromptR1.

\subsection{Main Results}
\label{subsec:main_results}

\begin{table}[!htbp]
\setlength{\tabcolsep}{4pt}
\centering
\caption{
Performance comparison (\%; mean $\pm$ std over seeds $\{1,42,2026\}$).
LBench denotes LiveBench-Math. Best/second-best results are bold/underlined.
}
\label{tab:main_results}

\small
\resizebox{\columnwidth}{!}{
\begin{tabular}{lccccccc}
\toprule
\multirow{2}{*}{\textbf{Method}}
& \textbf{Instruction}
& \multicolumn{2}{c}{\textbf{Math Reasoning}}
& \multicolumn{3}{c}{\textbf{Classification}}
& \multirow{2}{*}{\textbf{Avg.}}
\\
\cmidrule(lr){2-2}
\cmidrule(lr){3-4}
\cmidrule(lr){5-7}
&
IFBench
&
AIME
&
LBench
&
SST5
&
Subj
&
TREC
&
\\
\midrule

\multicolumn{8}{l}{\textit{Training-free APO Methods}}
\\

TextGrad \citep{yuksekgonul2024textgrad}
& \meanstd{36.73}{0.28}
& \meanstd{18.89}{1.57}
& \meanstd{59.53}{0.62}
& \meanstd{54.34}{0.28}
& \meanstd{68.70}{0.04}
& \meanstd{85.07}{0.93}
& $53.88$
\\

SPO \citep{xiang2025self}
& \meanstd{25.06}{3.54}
& \meanstd{55.55}{3.14}
& \meanstd{57.63}{0.05}
& \meanstd{54.74}{0.48}
& \meanstd{72.93}{0.20}
& \meanstd{72.60}{0.82}
& $56.42$
\\

Trace \citep{cheng2024trace}
& \meanstd{26.08}{1.25}
& \meanstd{57.78}{1.57}
& \meanstd{57.13}{0.17}
& \meanstd{52.46}{0.26}
& \meanstd{73.85}{0.40}
& \meanstd{76.60}{0.43}
& $57.32$
\\

GEPA \citep{agrawal2025gepa}
& \meanstd{36.39}{1.69}
& \meanstd{57.78}{3.14}
& \meanstd{55.73}{2.25}
& \meanstd{53.51}{0.44}
& \meanstd{80.18}{0.80}
& \meanstd{86.00}{0.33}
& $61.60$
\\

\midrule

\multicolumn{8}{l}{\textit{Training-based APO Methods}}
\\

Zero-shot
& \meanstd{33.55}{0.97}
& \meanstd{57.78}{1.57}
& \meanstd{54.67}{0.26}
& \meanstd{54.31}{0.51}
& \meanstd{68.17}{0.08}
& \meanstd{85.40}{0.33}
& $58.98$
\\

SFT
& \meanstd{37.18}{0.43}
& \meanstd{58.89}{1.57}
& \meanstd{58.13}{0.69}
& \meanstd{54.13}{0.80}
& \meanstd{70.37}{0.15}
& \meanstd{88.40}{0.43}
& $61.18$
\\

GRPO ($\mathcal{R}_{out}$)
& \meanstd{38.08}{0.50}
& \meanstd{57.78}{5.67}
& \meanstd{58.70}{1.72}
& \meanstdu{55.93}{0.32}
& \meanstdu{82.42}{0.54}
& \meanstdu{89.73}{0.09}
& $\underline{63.77}$
\\

StablePrompt \citep{kwon2024stableprompt}
& \meanstd{27.66}{0.58}
& \meanstd{58.89}{1.57}
& \meanstdu{62.10}{1.56}
& \meanstd{54.88}{0.72}
& \meanstd{77.63}{0.41}
& \meanstd{87.87}{0.25}
& $61.51$
\\

PromptR1 \citep{liu2025prompt}
& \meanstdu{38.66}{0.32}
& \meanstdu{63.30}{4.77}
& \meanstd{58.27}{0.61}
& \meanstd{55.76}{0.07}
& \meanstd{79.90}{0.11}
& \meanstd{77.40}{0.85}
& $62.22$
\\

\midrule

\rowcolor{propolavender}
\textbf{ProPO}
& \meanstdb{40.59}{0.43}
& \meanstdb{71.11}{1.57}
& \meanstdb{63.93}{0.78}
& \meanstdb{58.71}{0.46}
& \meanstdb{93.87}{0.52}
& \meanstdb{93.20}{0.29}
& $\mathbf{70.24}$
\\

\bottomrule
\end{tabular}
}
\end{table}

The accuracy performance of all compared methods across the three major task categories, comprising six benchmark datasets, is presented in Table \ref{tab:main_results}.
Empirical results demonstrate that our proposed multi-dimensional reward-based optimization framework achieves significant and globally optimal performance across all evaluation dimensions. In classification tasks emphasizing format and boundary control (e.g., Subj and TREC), our method achieves absolute performance leaps of 25.70\% and 7.8\% over the unoptimized Zero-shot Baseline, respectively. Furthermore, it comfortably outperforms the SFT and GRPO baselines, thoroughly validating that the Process Logic Reward effectively guides the model to internalize task constraints. Notably, in the AIME-2026 task, which requires exceptionally deep logical chains, our method leads by a wide margin with an accuracy of 71.11\%. This successfully overcomes the inherent bottleneck of mainstream APO methods, which frequently trap the optimization process in local optima within complex solution spaces.

\paragraph{Performance Across Policy Backbones.}

\begin{wrapfigure}{r}{0.48\textwidth}
    \vspace{-0.7\baselineskip}
    \centering
    \includegraphics[width=\linewidth]{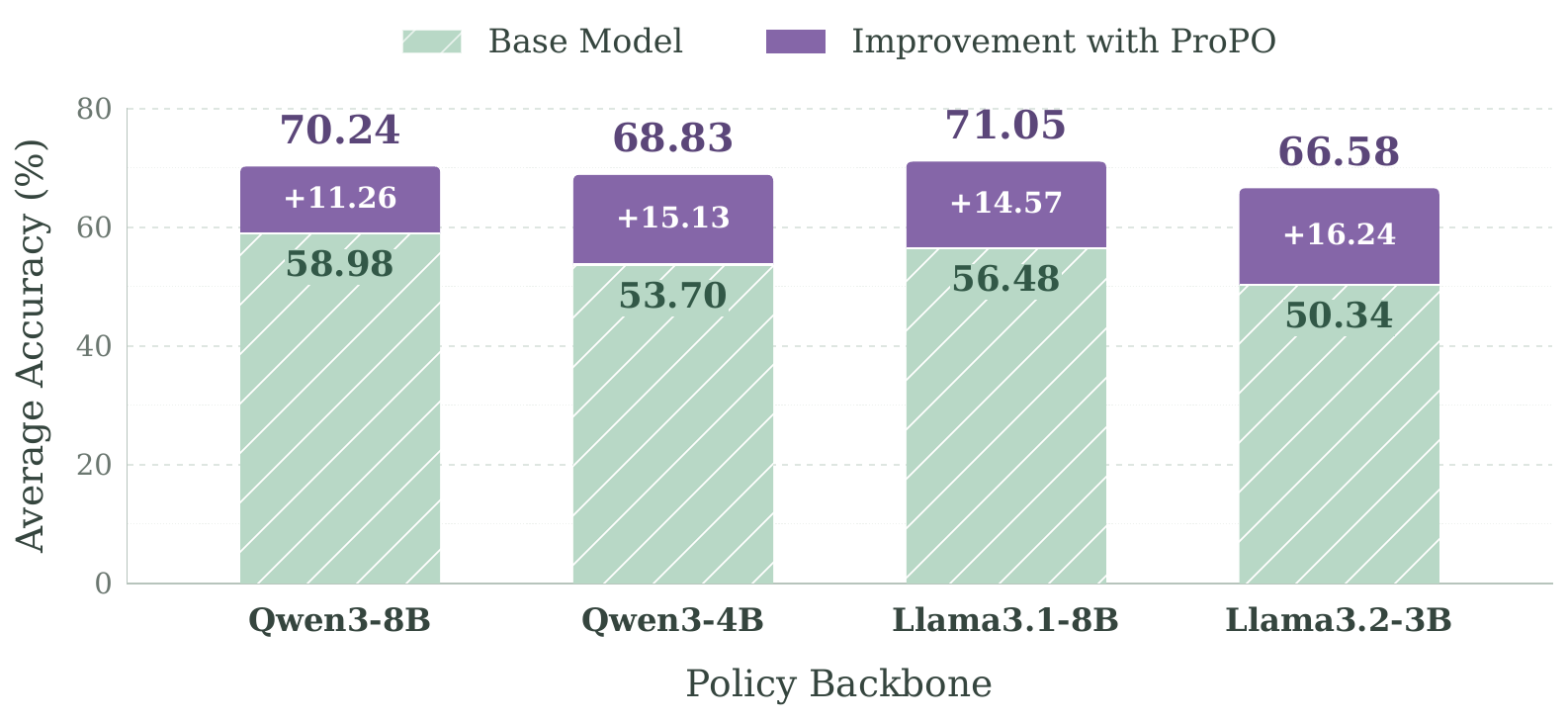}
    \captionsetup{skip=2pt}
    \caption{Average performance gains of ProPO across different policy backbones.}
    \label{fig:backbone_gain_main}
    \vspace{-0.5\baselineskip}
\end{wrapfigure}

We further evaluate ProPO with four policy backbones from the Qwen and Llama
families and different parameter scales. As shown in
Figure~\ref{fig:backbone_gain_main}, ProPO improves all evaluated backbones,
with average gains ranging from 11.26 to 16.24 percentage points, indicating
that the gains are not restricted to a single backbone configuration.

Specifically, Qwen3-8B, Qwen3-4B, Llama3.1-8B, and Llama3.2-3B improve by
11.26, 15.13, 14.57, and 16.24 percentage points, respectively.
These results show that ProPO remains effective across different model families
and scales, supporting its broader applicability across different policy architectures.
Detailed benchmark-level results are provided in
Appendix~\ref{appendix:backbone_generalization}.

\subsection{Ablation Study}
\label{subsec:ablation}

To investigate the independent contributions of each dimension within the composite reward signal, we ablate both the three reward dimensions and the individual consistency checks within the Process Logic Reward.

\begin{table}[!htbp]
\setlength{\tabcolsep}{3.5pt}
\centering
\caption{
Ablation of the multi-dimensional reward components.
Results are mean $\pm$ standard deviation over seeds $\{1,42,2026\}$.
}
\label{tab:reward_ablation}

\small
\resizebox{\columnwidth}{!}{
\begin{tabular}{lccccccc}
\toprule
\textbf{Method}
& \textbf{IFBench}
& \textbf{AIME}
& \textbf{LBench}
& \textbf{SST5}
& \textbf{Subj}
& \textbf{TREC}
& \textbf{Avg.} \\
\midrule

GRPO ($\mathcal{R}_{out}$)
& \meanstd{38.08}{0.50}
& \meanstd{57.78}{5.67}
& \meanstd{58.70}{1.72}
& \meanstd{55.93}{0.32}
& \meanstd{82.42}{0.54}
& \meanstd{89.73}{0.09}
& $63.77$
\\

w/o $\mathcal{R}_{out}$
& \meanstd{37.53}{0.71}
& \meanstd{57.78}{3.14}
& \meanstd{57.80}{0.28}
& \meanstd{55.17}{0.06}
& \meanstd{87.27}{0.34}
& \meanstd{91.27}{0.09}
& $64.47$
\\

w/o $\mathcal{R}_{rubric}$
& \meanstd{38.20}{0.87}
& \meanstdu{62.22}{1.57}
& \meanstd{58.20}{1.44}
& \meanstd{57.51}{0.08}
& \meanstd{91.20}{0.16}
& \meanstd{91.93}{0.34}
& $66.54$
\\

w/o $\mathcal{R}_{proc}$
& \meanstdu{39.68}{0.58}
& \meanstdu{62.22}{4.16}
& \meanstdu{61.13}{0.38}
& \meanstdu{57.70}{0.51}
& \meanstdu{91.30}{0.46}
& \meanstdu{92.07}{0.09}
& $\underline{67.35}$
\\

\midrule

\rowcolor{propolavender}
\textbf{ProPO (Full)}
& \meanstdb{40.59}{0.43}
& \meanstdb{71.11}{1.57}
& \meanstdb{63.93}{0.78}
& \meanstdb{58.71}{0.46}
& \meanstdb{93.87}{0.52}
& \meanstdb{93.20}{0.29}
& $\mathbf{70.24}$
\\

\bottomrule
\end{tabular}
}
\end{table}

As shown in Table~\ref{tab:reward_ablation}, the full multi-dimensional reward
achieves the highest average accuracy of 70.24\%, outperforming outcome-only
GRPO by 6.47 percentage points. Removing $\mathcal{R}_{out}$ causes the
largest drop to 64.47\%, showing that execution feedback remains essential for
assessing downstream prompt effectiveness. Removing $\mathcal{R}_{rubric}$
reduces the average accuracy to 66.54\%, indicating that instance-level rubric
supervision provides fine-grained optimization feedback. Removing
$\mathcal{R}_{proc}$ yields 67.35\%, showing that explicit supervision of the
prompt optimization process provides additional benefits beyond outcome and
rubric feedback.

\begin{table}[!htbp]
    \centering
    \small
    \setlength{\tabcolsep}{3.5pt}

    \caption{
    Ablation study of individual components in the Process Logic Reward.
    Results are mean $\pm$ standard deviation over seeds $\{1,42,2026\}$.
    }
    \label{tab:process_ablation}

    \resizebox{\linewidth}{!}{%
    \begin{tabular}{lccccccc}
        \toprule
        \textbf{Method}
        & \textbf{IFBench}
        & \textbf{AIME}
        & \textbf{LBench}
        & \textbf{SST-5}
        & \textbf{Subj}
        & \textbf{TREC}
        & \textbf{Avg.} \\
        \midrule

        w/o $S_{\mathrm{exec}}$
        & $38.88 \pm 0.97$
        & $\mathbf{71.11 \pm 3.14}$
        & $\mathbf{64.20 \pm 0.43}$
        & $58.26 \pm 0.09$
        & $\mathbf{94.08 \pm 0.17}$
        & $93.00 \pm 0.28$
        & 69.92 \\

        w/o $S_{\mathrm{act}}$
        & $38.88 \pm 0.42$
        & $68.89 \pm 1.57$
        & $62.07 \pm 0.29$
        & $58.04 \pm 0.53$
        & $93.08 \pm 0.25$
        & $92.47 \pm 0.41$
        & 68.91 \\

        w/o $S_{\mathrm{diag}}$
        & $37.99 \pm 0.33$
        & $65.56 \pm 1.57$
        & $61.80 \pm 0.73$
        & $57.92 \pm 0.24$
        & $91.88 \pm 0.65$
        & $92.00 \pm 0.16$
        & 67.86 \\

        w/o $\mathcal{R}_{\mathrm{proc}}$
        & $39.68 \pm 0.58$
        & $62.22 \pm 4.16$
        & $61.13 \pm 0.38$
        & $57.70 \pm 0.51$
        & $91.30 \pm 0.46$
        & $92.07 \pm 0.09$
        & 67.35 \\

        \midrule

        \rowcolor{propolavender}
        \textbf{ProPO (Full)}
        & $\mathbf{40.59 \pm 0.43}$
        & $\mathbf{71.11 \pm 1.57}$
        & $63.93 \pm 0.78$
        & $\mathbf{58.71 \pm 0.46}$
        & $93.87 \pm 0.52$
        & $\mathbf{93.20 \pm 0.29}$
        & \textbf{70.24} \\

        \bottomrule
    \end{tabular}%
    }
\end{table}

We further examine the internal design of the Process Logic Reward by
individually removing its diagnosis, action, and execution consistency checks
while retaining the remaining components.

As shown in Table~\ref{tab:process_ablation}, removing any individual
consistency check reduces the average accuracy. Among the three components,
removing $S_{\mathrm{diag}}$ causes the largest decrease, lowering the average
accuracy from 70.24\% to 67.86\%. Removing $S_{\mathrm{act}}$ and
$S_{\mathrm{exec}}$ reduces the average accuracy to 68.91\% and 69.92\%,
respectively. Removing the entire Process Logic Reward further reduces the
average accuracy to 67.35\%. These results indicate that diagnosis, action,
and execution consistency jointly contribute to explicitly supervising the
prompt optimization process.

Overall, the ablation results show that the three reward dimensions provide
complementary supervision, while the three consistency checks within
$\mathcal{R}_{proc}$ jointly support process-level supervision.Representative failure cases are presented in
Section~\ref{subsubsec:process_logic}, and further analysis of Process Logic
Reward integration strategies is provided in
Appendix~\ref{appendix:process_reward_analysis}.

\subsection{Further Analysis}
\label{subsec:further_analysis}

We further analyze ProPO from three complementary perspectives:
trajectory-driven reflection, the granularity of rubric supervision, and
computational efficiency. These analyses provide additional insights into how
ProPO refines prompts, benefits from fine-grained evaluation criteria, and
balances optimization effectiveness with computational cost.

\begin{figure}[!htbp]
    \centering
    \includegraphics[width=0.97\linewidth]{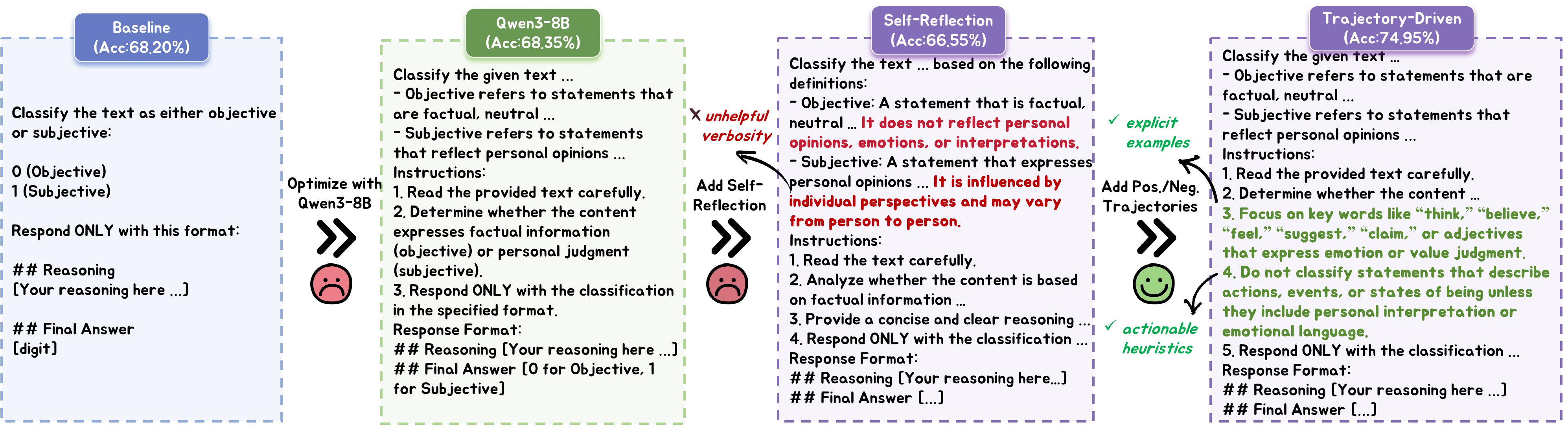}
    \caption{
    Qualitative comparison of prompt refinement strategies.
    Trajectory-driven reflection leverages successful and failed execution
    examples to produce more targeted prompt revisions.
    }
    \label{fig:trajectory_reflection_main}
\end{figure}

\paragraph{Trajectory-Driven Reflection.}
To elucidate the necessity of empirical execution feedback, Figure \ref{fig:trajectory_reflection_main} visually compares prompt evolution for the Subjectivity Classification task.

Empirical results indicate that a pure reflection mechanism is largely ineffective. When relying solely on historical prompts, the policy model struggles to determine a valid optimization direction, often modifying irrelevant details. As shown in Figure \ref{fig:trajectory_reflection_main}, this ungrounded reflection merely generates verbose, generic definitions, degrading accuracy from 68.35\% to 66.55\%.

In contrast, incorporating positive and negative reasoning trajectories provides critical empirical grounding. By contrasting successful and failed executions, the model can easily pinpoint the root causes of errors. This trajectory-driven approach induces the generation of concrete exemplars and highly specific heuristics (e.g., targeted semantic indicators and explicit boundaries for action-based statements), which substantially boosts task accuracy to 74.95\%. This visual evidence demonstrates that contrastive trajectory feedback is essential to guide the model away from spurious hallucinations and toward targeted, high-quality prompt optimization.

\begin{table}[H]
    \centering
    \caption{
    Impact of rubric granularity on performance.
    Results are mean $\pm$ std over seeds $\{1,42,2026\}$.
    $\Delta$ denotes the change relative to w/o $\mathcal{R}_{rubric}$.
    }
    \label{tab:rubric_granularity}

    \small
    \setlength{\tabcolsep}{3.2pt}

    \resizebox{\linewidth}{!}{
    \begin{tabular}{lcccccccc}
        \toprule
        \textbf{Rubric Strategy}
        & \textbf{IFBench}
        & \textbf{AIME}
        & \textbf{LBench}
        & \textbf{SST5}
        & \textbf{Subj}
        & \textbf{TREC}
        & \textbf{Avg.}
        & \textbf{$\Delta$} \\
        \midrule

        Without Rubric
        & \meanstd{38.20}{0.87}
        & \meanstd{62.22}{1.57}
        & \meanstd{58.20}{1.44}
        & \meanstdu{57.51}{0.08}
        & \meanstdu{91.20}{0.16}
        & \meanstd{91.93}{0.34}
        & $66.54$
        & -- \\

        \rowcolor{gray!8}
        Manually Written
        & \meanstdu{39.00}{0.58}
        & \meanstd{62.22}{1.57}
        & \meanstd{59.83}{0.93}
        & \meanstd{52.82}{1.33}
        & \meanstd{88.22}{0.34}
        & \meanstdu{92.27}{0.62}
        & $65.73$
        & {\color{mutedred}$-0.81$} \\

        Dataset-level
        & \meanstd{38.66}{0.80}
        & \meanstdu{65.56}{1.57}
        & \meanstdu{59.93}{1.13}
        & \meanstd{54.21}{0.66}
        & \meanstd{89.52}{0.21}
        & \meanstd{91.80}{0.16}
        & $\underline{66.61}$
        & {\color{mutedgreen}$\underline{+0.07}$} \\

        \midrule

        \rowcolor{propolavender}
        \textbf{Instance-level (Ours)}
        & \meanstdb{40.59}{0.43}
        & \meanstdb{71.11}{1.57}
        & \meanstdb{63.93}{0.78}
        & \meanstdb{58.71}{0.46}
        & \meanstdb{93.87}{0.52}
        & \meanstdb{93.20}{0.29}
        & $\mathbf{70.24}$
        & {\color{mutedgreen}$\mathbf{+3.70}$} \\

        \bottomrule
    \end{tabular}
    }
\end{table}
\paragraph{Impact of Rubric Granularity.}
\label{subsubsec:rubric_granularity}

We further investigate how the granularity of rubric supervision affects
prompt optimization. We compare manually written rubrics, dataset-level
rubrics, and our instance-level rubrics against the setting without rubric
supervision.

Table~\ref{tab:rubric_granularity} reveals that rubric effectiveness critically depends on granularity. Instance-level rubrics achieve \textbf{+3.70\%} average gain (with +8.89\% on AIME), whereas manually written and dataset-level rubrics degrade performance by 0.81\% and improve performance by 0.07\%, respectively. This result stems from \textit{semantic misalignment}: fixed prompts lack task adaptability, while dataset-level rubrics introduce noise when samples exhibit heterogeneous reasoning patterns. Conversely, our adative instance-level approach captures sample-specific constraints, enabling contextualized optimization. This validates a key insight: \textit{fine-grained, adaptive evaluation is essential for process learning}. Generic rubrics fail to provide the precise supervision required for LLMs to internalize optimization mechanics. Further details on rubric granularity are provided in Appendix~\ref{appendix:rubrics}.

\paragraph{Verification of the Step-wise Process Logic}
\label{subsubsec:process_logic}

Effective prompt optimization demands strict logical consistency across the reflection trajectory. Figure \ref{fig:process_logic} delineates how breakdowns in this cognitive chain degrade prompt quality across three canonical failure modes:

\begin{figure}[htbp]
    \centering
    \includegraphics[width=\textwidth]{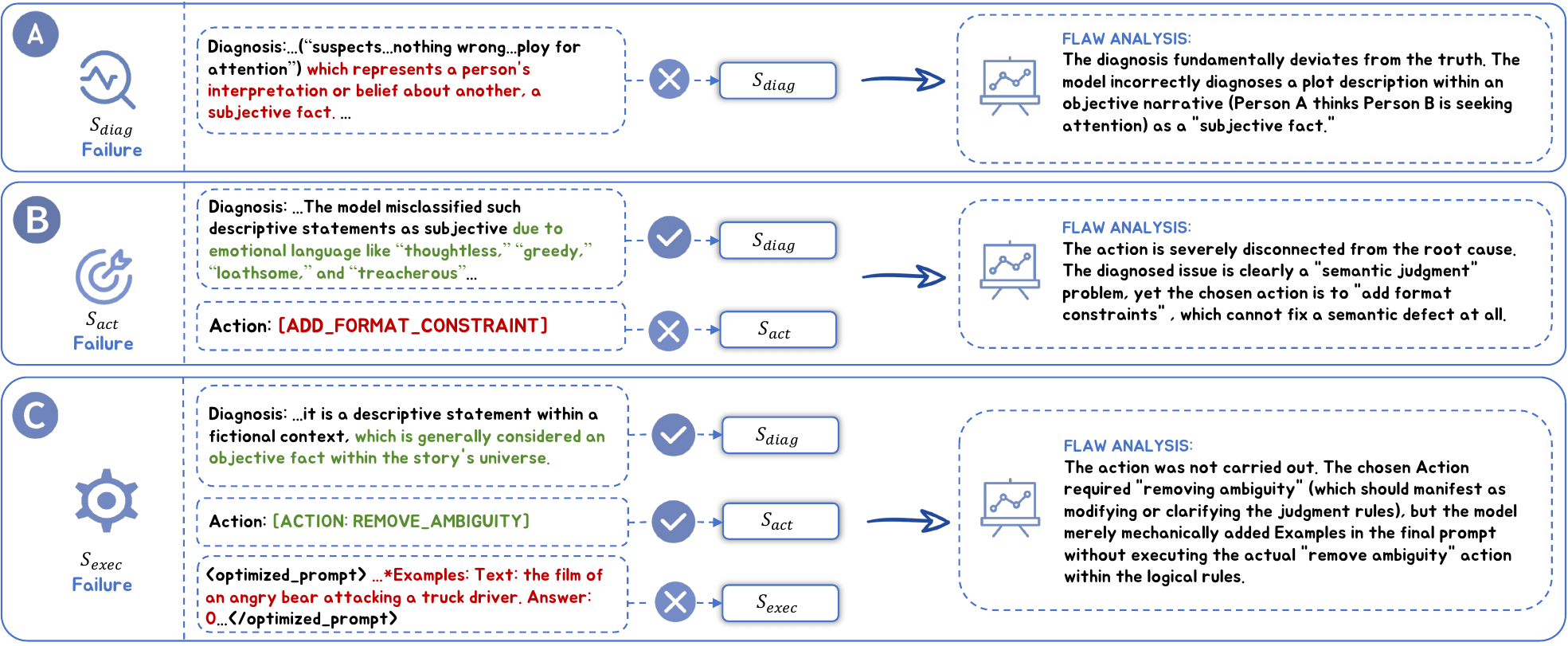}
    \caption{Visualization of process logic breakdowns. Maintaining an unbroken cognitive chain is imperative. (A) $S_{\text{diag}}$ Failure introduces misguided rules via incorrect attribution; (B) $S_{\text{act}}$ Failure prescribes misaligned actions, leaving core vulnerabilities unaddressed; (C) $S_{\text{exec}}$ Failure executes superficial fixes. Our framework penalizes these disjointed trajectories to guarantee logical consistency.}
    \label{fig:process_logic}
\end{figure}

\textbf{(A) $S_{\text{diag}}$ Failure (Diagnosis Error):} Misattributing the root cause (e.g., mischaracterizing an objective narrative as a "subjective fact") prompts the formulation of unfounded rules. This introduces erroneous constraints that confound the downstream model and degrade performance on previously solved distributions.

\textbf{(B) $S_{\text{act}}$ Failure (Action Misalignment):} Even with a correct diagnosis, prescribing a mismatched resolution (e.g., applying structural formatting to resolve a semantic ambiguity) leaves the core vulnerability unaddressed. Injecting these extraneous instructions merely dilutes the model's attention without conferring performance gains.

\textbf{(C) $S_{\text{exec}}$ Failure (Execution Failure):} Failing to implement a valid strategy (e.g., superficially inserting an example instead of revising the core judgment rules) misdirects the generation phase, rendering the refinement attempt entirely ineffective.

By rigorously verifying component-wise coherence, our framework penalizes these disjointed trajectories, ensuring that every prompt follows a cohesive and well-executed optimization rationale.

\paragraph{Computational Efficiency.}

\begin{wraptable}{r}{0.48\textwidth}
    \vspace{-0.25\baselineskip}
    \centering
    \captionsetup{skip=3pt}
    \caption{Computational efficiency comparison.}
    \label{tab:efficiency_compact}

    \footnotesize
    \setlength{\tabcolsep}{2.2pt}
    \renewcommand{\arraystretch}{0.98}

    \resizebox{\linewidth}{!}{
    \begin{tabular}{lccccc}
        \toprule
        \textbf{Method}
        & \textbf{Time}
        & \textbf{/Step}
        & \textbf{GPU}
        & \textbf{Steps}
        & \textbf{Avg.} \\
        \midrule

        \multicolumn{6}{l}{\textit{Training-free}} \\
        TextGrad
        & $2.46\mathrm{h}$
        & $8.20\mathrm{m}$
        & --
        & $3$
        & $53.88$ \\

        SPO
        & $3.07\mathrm{h}$
        & $7.68\mathrm{m}$
        & --
        & $4$
        & $56.42$ \\

        TRACE
        & $7.94\mathrm{h}$
        & $26.48\mathrm{m}$
        & --
        & $3$
        & $57.32$ \\

        GEPA
        & $1.08\mathrm{h}$
        & $0.67\mathrm{m}$
        & --
        & $5$
        & $61.60$ \\

        \midrule

        \multicolumn{6}{l}{\textit{Training-based}} \\
        StablePrompt
        & $14\mathrm{h}$
        & $5.65\mathrm{m}$
        & $8{\times}\mathrm{A100}$
        & $40$
        & $61.51$ \\

        PromptR1
        & $29\mathrm{h}$
        & $39.90\mathrm{m}$
        & $8{\times}\mathrm{A100}$
        & $30$
        & $62.22$ \\

        ProPO@20
        & $2.6\mathrm{h}$
        & $8.05\mathrm{m}$
        & $8{\times}\mathrm{A100}$
        & $20$
        & $66.58$ \\

        \textbf{ProPO}
        & $\mathbf{12}\mathrm{h}$
        & $8.05\mathrm{m}$
        & $8{\times}\mathrm{A100}$
        & $80$
        & $\mathbf{70.24}$ \\

        \bottomrule
    \end{tabular}
    }

    \vspace{-0.5\baselineskip}
\end{wraptable}

We examine the computational cost and performance of ProPO. At the
20-step checkpoint, ProPO reaches 66.58\% average accuracy in approximately
2.6 hours, already exceeding GEPA (61.60\%), StablePrompt (61.51\%), and
PromptR1 (62.22\%). Continuing training to 80 steps further improves the
average accuracy to 70.24\% within 12 hours. Under matched training settings on
$8\times$A100 GPUs, ProPO outperforms StablePrompt and PromptR1 by 8.73 and
8.02 percentage points, respectively, while requiring less total runtime.

ProPO has an average per-step latency of 8.05 minutes, compared with
5.65 minutes for StablePrompt and 39.90 minutes for PromptR1. Although
training-free methods require less wall-clock time, they achieve lower average
accuracy under our evaluation setting. Overall, ProPO achieves a favorable
balance between computational cost and performance.A detailed latency breakdown is provided in
Appendix~\ref{app:latency_breakdown}.

\section{Limitations and Future Work}
\label{sec:limitations}

While our framework achieves strong empirical results, two primary challenges remain. First, the reliance on a teacher model for rubric generation imposes an upper bound on the policy's exploratory capabilities. Second, invoking large judge models during RL training incurs substantial computational overhead, particularly for long-trajectory sampling and scoring. Future work could explore self-evolving mechanisms where the policy model learns to autonomously refine its own optimization strategies through iterative self-assessment, progressively reducing dependency on external supervision. Additionally, extending our approach to open-ended creative tasks and multi-modal prompt optimization represents another promising direction.

\section{Conclusion}
\label{sec:conclusion}

This paper proposes a trajectory-driven process learning framework for prompt optimization guided by multi-dimensional composite rewards, shifting the APO paradigm from searching for optimal prompts to explicitly learning \textit{how} to derive them.
We introduce a reflection mechanism that leverages historical reasoning trajectories of both positive and negative samples during RL exploration, enabling iterative deduction of superior prompts.
We design a composite reward function combining outcome, adaptive rubric, and process logic rewards, providing fine-grained and denser signals.
Extensive experiments across text classification, mathematical reasoning, and long-context instruction following show that by enabling the model to learn the prompt optimization process, our framework achieves better acquisition of high-quality prompts and outperforms existing state-of-the-art baselines, providing a new perspective for prompt optimization.

\bibliographystyle{unsrt}
\newpage
\bibliography{ref}

\newpage

\FloatBarrier
\appendix

\section{Implementation and Reproducibility}
\label{appendix:implementation_details}

This appendix details the implementation of ProPO, including SFT and GRPO
training configurations, data allocation, and prompt templates for prompt
optimization, trajectory reflection, offline rubric construction, and reward
evaluation. The main experiments use Qwen3-8B-Instruct as the prompt optimization policy, Qwen3-8B as the surrogate
execution model, GPT-4.1 as the offline teacher model, and Qwen3-32B as the
reward judge. All training experiments are conducted on 8 NVIDIA A100 GPUs.


\subsection{Training Configuration}
\label{appendix:training_configuration}

ProPO follows a progressive training pipeline consisting of supervised
fine-tuning (SFT) for cold-start initialization, followed by online
reinforcement learning with GRPO.

\paragraph{Supervised Fine-Tuning.}
We initialize the Qwen3-8B-Instruct policy model through SFT to inject prior
knowledge of instruction rewriting and structured prompt-reflection formats.
We employ Low-Rank Adaptation (LoRA) with rank $r=8$ and scaling parameter
$\alpha=32$, together with DeepSpeed ZeRO-2 for memory-efficient distributed
training. The learning rate is set to $1\times10^{-4}$ and the global batch
size is 16. The SFT stage requires approximately 20 minutes on 8 NVIDIA A100
GPUs.

\paragraph{Reinforcement Learning.}
Starting from the SFT-initialized policy, we perform trajectory-driven prompt
optimization using GRPO. For each optimization context, the policy
samples $n=6$ candidate trajectories. We use a fixed KL-divergence coefficient
of $\beta=0.01$ and reduce the Actor learning rate to $1\times10^{-6}$.
The global micro-batch size is 256. To accommodate historical optimization
trajectories, the maximum input sequence length is set to 6,144 tokens and the
maximum generation length is 2,048 tokens. The full optimization procedure
runs for 80 GRPO steps and requires approximately 12 hours on 8 NVIDIA A100
GPUs.

For the multi-seed evaluation, we repeat the experiments using random seeds
$\{1,42,2026\}$ and report the mean and standard deviation across the three
runs.

\begin{table}[H]
    \centering
    \small
    \setlength{\tabcolsep}{5pt}
    \renewcommand{\arraystretch}{1.08}
    \caption{
    Training configuration used in the main ProPO experiments.
    }
    \label{tab:implementation_hyperparameters}
    \begin{tabular}{lll}
        \toprule
        \textbf{Stage}
        & \textbf{Hyperparameter}
        & \textbf{Value} \\
        \midrule

        SFT
        & Policy model
        & Qwen3-8B-Instruct \\

        & LoRA rank $r$
        & 8 \\

        & LoRA $\alpha$
        & 32 \\

        & Learning rate
        & $1\times10^{-4}$ \\

        & Global batch size
        & 16 \\

        & Distributed training
        & DeepSpeed ZeRO-2 \\

        & Wall-clock time
        & $\sim$20 min \\

        \midrule

        GRPO
        & Policy model
        & Qwen3-8B-Instruct \\

        & Surrogate model
        & Qwen3-8B-Instruct \\

        & Reward judge
        & Qwen3-32B \\

        & Trajectories per context $n$
        & 6 \\

        & KL coefficient $\beta$
        & 0.01 \\

        & Actor learning rate
        & $1\times10^{-6}$ \\

        & Global micro-batch size
        & 256 \\

        & Maximum input length
        & 6,144 \\

        & Maximum output length
        & 2,048 \\

        & Optimization steps
        & 80 \\

        & Wall-clock time
        & $\sim$12 h \\

        \bottomrule
    \end{tabular}
\end{table}


\subsection{Data Allocation}
\label{appendix:data_allocation}

To construct data for prompt optimization, we leverage the auxiliary training
instances adopted in previous automatic prompt optimization studies, including
GEPA and EvoPrompt~\citep{agrawal2025gepa,tong2025evoprompt}. For example, since the
AIME evaluation benchmark contains only a limited number of problems, we
utilize additional training instances from these APO settings to construct
prompt optimization pairs and instance-level evaluation rubrics. All data
used during training are strictly separated from the final evaluation sets to
prevent data leakage and ensure fair evaluation.

The SFT stage contains 6,000 samples, with 1,000 samples drawn from each of
the six evaluated benchmarks. The RL stage uses a separate pool of 10,000
samples, including 9,000 optimization samples and 1,000 held-out validation
samples.

\begin{table}[H]
    \centering
    \small
    \setlength{\tabcolsep}{5pt}
    \renewcommand{\arraystretch}{1.08}

    \caption{
    Data allocation across the six evaluated benchmarks.
    The RL-stage pool contains 9,000 optimization samples and an
    additional 1,000 held-out validation samples.
    }
    \label{tab:data_allocation}

    \begin{tabular}{lrrrrrrr}
        \toprule
        \textbf{Stage}
        & \textbf{IFBench}
        & \textbf{AIME}
        & \textbf{LBench}
        & \textbf{SST-5}
        & \textbf{Subj}
        & \textbf{TREC}
        & \textbf{Total} \\
        \midrule

        SFT
        & 1,000
        & 1,000
        & 1,000
        & 1,000
        & 1,000
        & 1,000
        & 6,000 \\

        RL-Train
        & 1,500
        & 1,500
        & 1,500
        & 1,500
        & 1,500
        & 1,500
        & 9,000 \\

        \midrule

        RL-Validation
        & \multicolumn{6}{c}{Held out from the remaining RL-stage samples}
        & 1,000 \\

        \bottomrule
    \end{tabular}
\end{table}


\subsection{Prompt Templates}
\label{appendix:prompt_templates}

To improve transparency and facilitate reproducibility, we provide the prompt
templates used in ProPO for prompt optimization, trajectory reflection,
rubric generation, rubric-based evaluation, and process-level evaluation.
These templates specify the instructions, inputs, and output formats used
at each stage, clarifying how optimization trajectories are generated and
how rubric and process rewards are evaluated.

\subsubsection{Historical Trajectory Reflection Prompt}
\label{appendix:reflection_prompt}

\begin{figure}[H]
    \centering
    \includegraphics[width=0.96\linewidth]{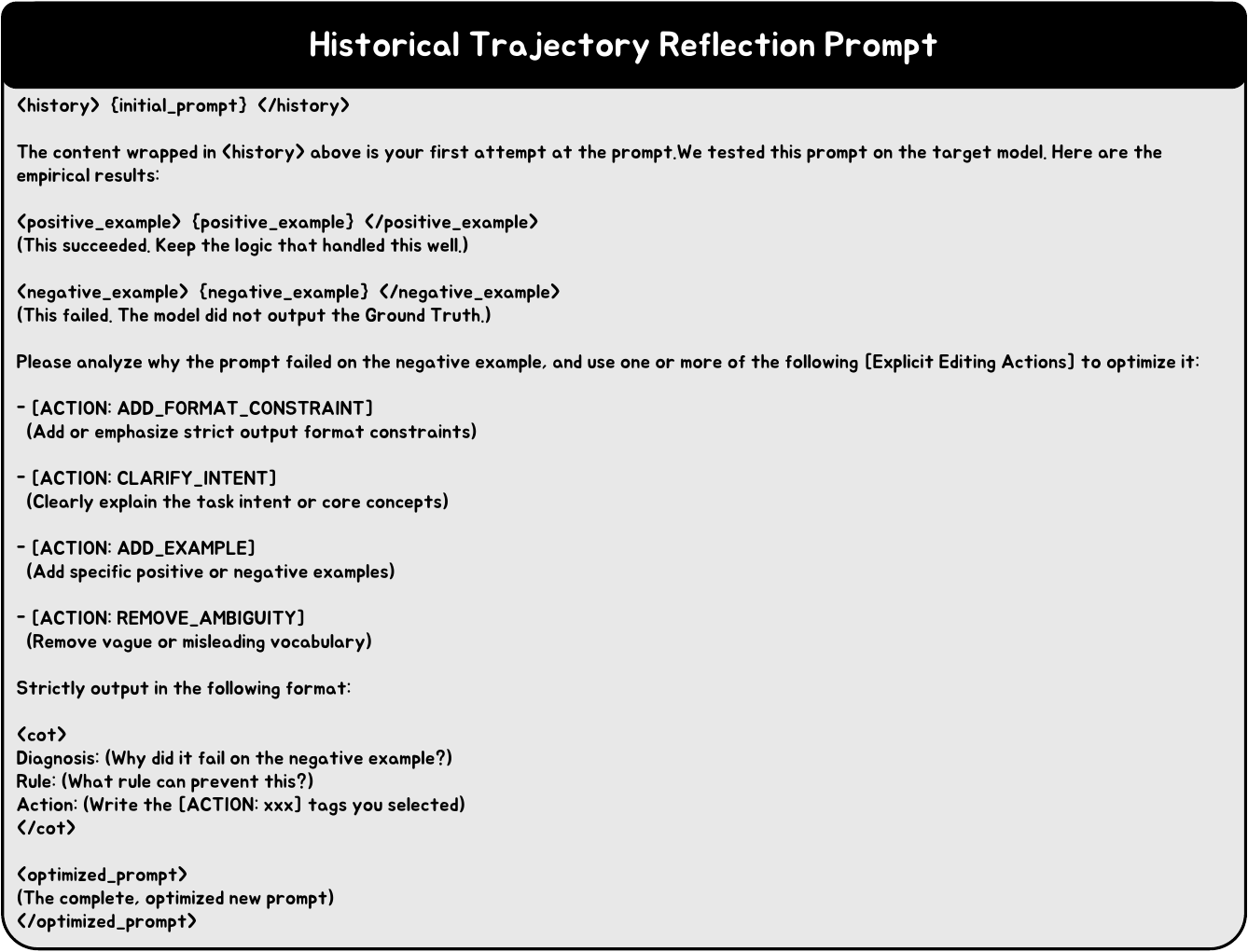}
    \caption{Historical trajectory reflection prompt.}
    \label{fig:reflection_prompt}
\end{figure}

\subsubsection{Initial Prompt Optimization Prompt}
\label{appendix:initial_opt_prompt}

\begin{figure}[H]
    \centering
    \includegraphics[width=0.96\linewidth]{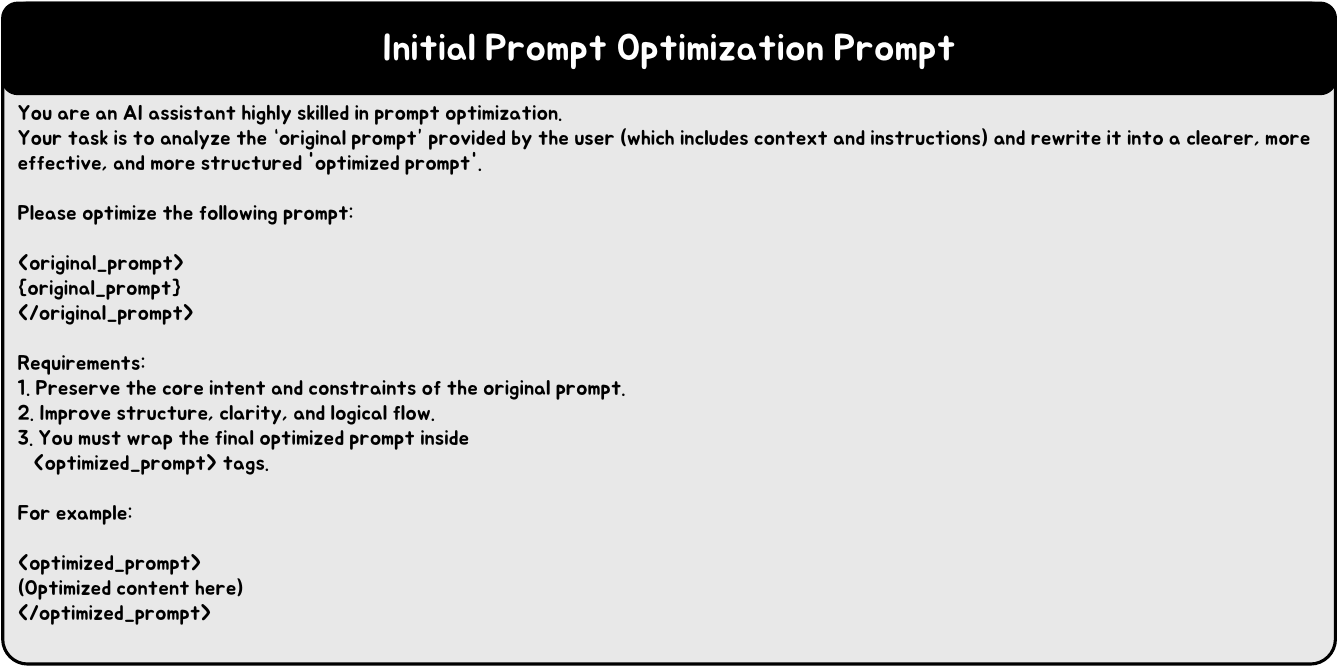}
    \caption{Initial prompt optimization template.}
    \label{fig:initial_opt_prompt}
\end{figure}

\subsubsection{Instance-Level Rubric Generation Prompt}
\label{appendix:teacher_prompt}

\begin{figure}[H]
    \centering
    \includegraphics[width=0.96\linewidth]{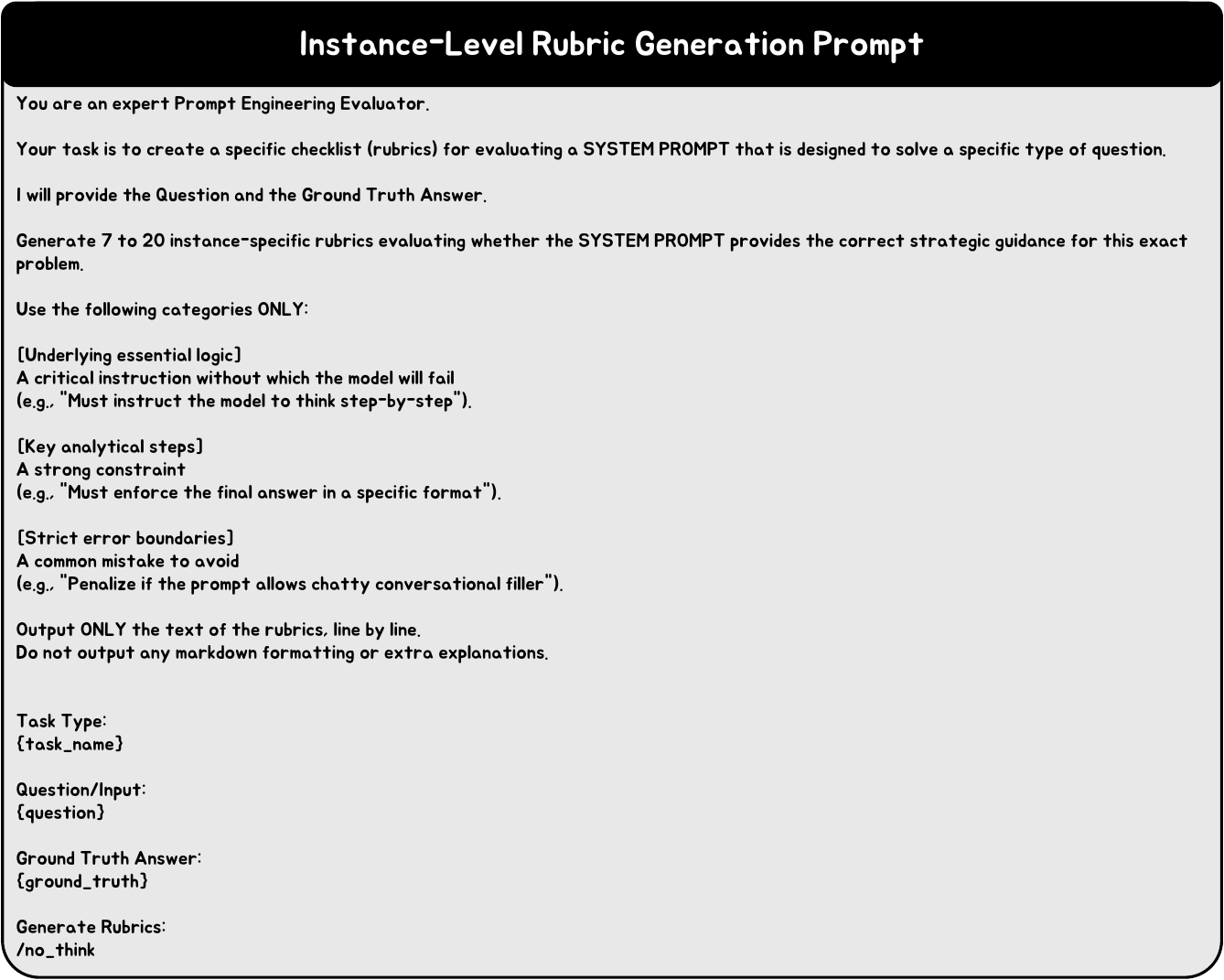}
    \caption{Instance-level rubric generation prompt.}
    \label{fig:rubric_generation_prompt}
\end{figure}

\subsubsection{Instance-Level Rubric Alignment Judge Prompt}
\label{appendix:rubric_judge_prompt}

\begin{figure}[H]
    \centering
    \includegraphics[width=0.96\linewidth]{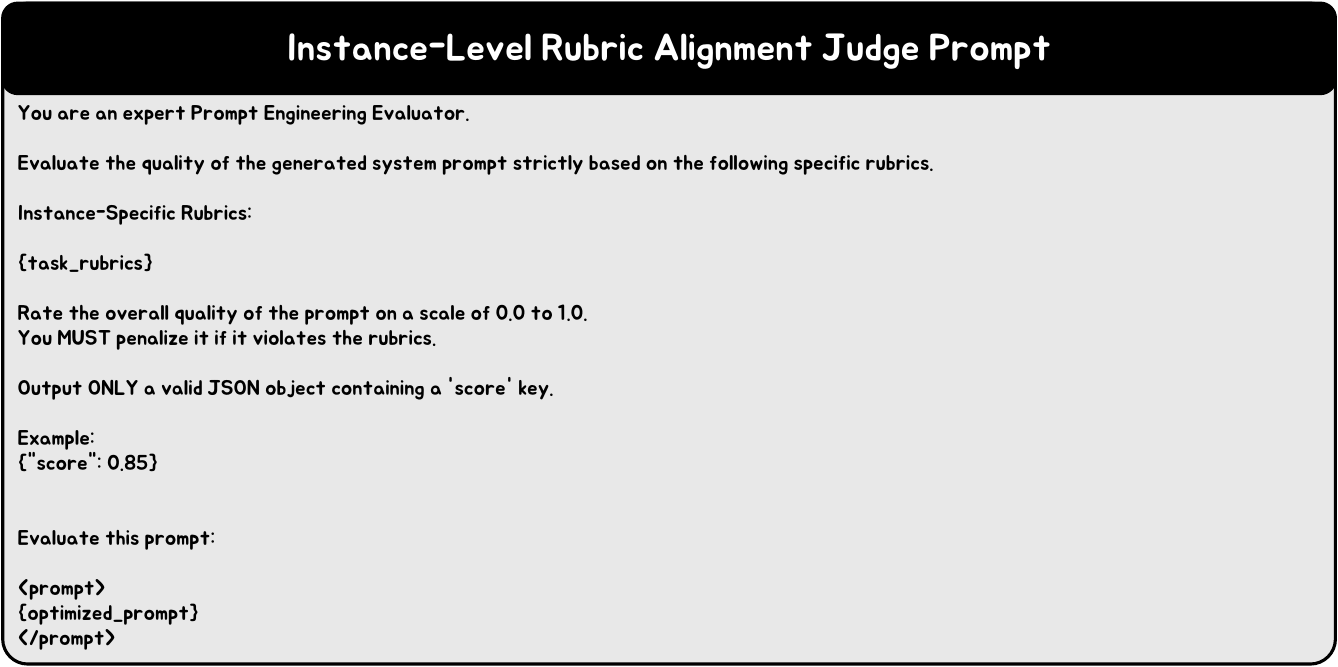}
    \caption{Instance-level rubric alignment judge prompt.}
    \label{fig:rubric_judge_prompt}
\end{figure}

\subsubsection{Process Logic Judge Prompt}
\label{appendix:process_judge_prompt}

\begin{figure}[H]
    \centering
    \includegraphics[width=0.96\linewidth]{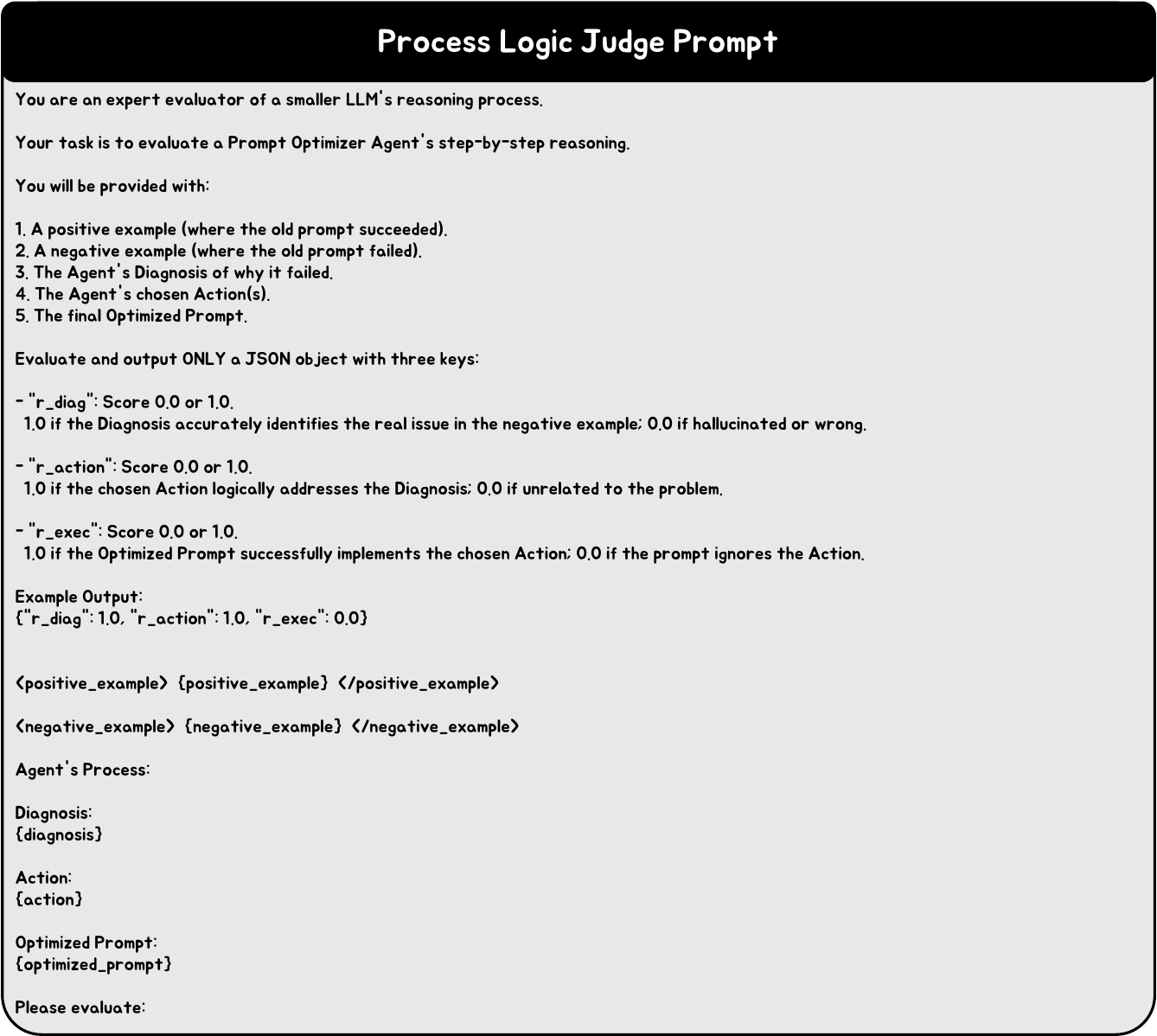}
    \caption{Process logic judge prompt.}
    \label{fig:process_judge_prompt}
\end{figure}

\section{Algorithmic Details}
\label{appendix:algorithm}

In this section, we present the formal summary of the Trajectory-Driven Prompt Optimization process.

\begin{algorithm}[H]
\caption{Trajectory-Driven Prompt Optimization Process Learning}
\label{alg:framework}
\begin{algorithmic}[1]
\STATE \textbf{Input:} Dataset $\mathcal{D} = \{(x_i, y_i)\}_{i=1}^N$, initial prompt $p_{\text{init}}$, meta-instruction $p_{\text{meta}}$
\STATE \textbf{Models:} Teacher $\mathcal{M}_{\text{teacher}}$, Surrogate $\mathcal{M}_{\text{surrogate}}$, Judge $\mathcal{M}_{\text{judge}}$
\STATE \textbf{Output:} Optimized policy $\pi_\theta$
\STATE \textit{// Stage 1: Offline Data Preparation}
\STATE Collect $(e^+, e^-)$ and generate $\mathcal{D}_{\text{SFT}}$
\FOR{each $(x_i, y_i) \in \mathcal{D}$}
    \STATE $\mathcal{R}_i \leftarrow \mathcal{M}_{\text{teacher}}(x_i, y_i; p_{\text{meta}})$
\ENDFOR
\STATE \textit{// Stage 2: Supervised Fine-Tuning}
\STATE Train $\pi_\theta$ by minimizing $\mathcal{L}_{\text{SFT}}(\theta)$ \COMMENT{Eq.~(2)}
\STATE \textit{// Stage 3: Reinforcement Learning via GRPO}
\FOR{iteration $t = 1$ to $T$}
    \FOR{context $c \sim \mathcal{D}$}
        \STATE Sample $\mathcal{G} = \{\tau_1, \ldots, \tau_K\}$ from $\pi_{\theta_{\text{old}}}$ where $\tau_k = \{d, r, a, p_{\text{opt}}\}$ \COMMENT{Eq.~(4)}
        \FOR{trajectory $\tau_k \in \mathcal{G}$}
            \STATE Compute $R_{\text{out}}(p_{\text{opt}})$, $R_{\text{rubric}}(p_{\text{opt}})$, $R_{\text{proc}}(\tau_k)$; obtain $R^{(k)}_{\text{total}}$ \COMMENT{Eq.~(5)-(8)}
        \ENDFOR
        \STATE Compute advantage $A_k = \frac{R^{(k)}_{\text{total}} - \mu_\mathcal{G}}{\sigma_\mathcal{G}}$ for all $\tau_k \in \mathcal{G}$ \COMMENT{Eq.~(3)}
        \STATE Update $\theta \leftarrow \theta + \alpha \nabla_\theta \mathcal{L}_{\text{GRPO}}(\theta)$ \COMMENT{Eq.~(3)}
    \ENDFOR
\ENDFOR
\STATE \textbf{return} $\pi_\theta$
\end{algorithmic}
\end{algorithm}

\FloatBarrier

\section{Adaptive Reward Balancing}
\label{app:reward_balancing}

ProPO combines outcome, rubric, and process rewards to supervise prompt
optimization. Although these signals provide complementary information,
their historical fluctuations can differ. Equal coefficients therefore
do not necessarily produce comparable contributions to reward variation.

We examine three adaptive weighting strategies based on historical reward
dispersion and compare them with the equal-weight formulation used in the
main experiments. These strategies change only the weighting coefficients
of the three reward components.

\subsection{Reward Weighting Strategies}
\label{app:reward_formulation}

Let $\hat{\sigma}_{j,t}$ denote the estimated historical standard
deviation of reward dimension $j\in\{o,r,p\}$, obtained from
EMA-based reward statistics. The weighted composite reward is
\begin{equation}
\mathcal{R}_{\mathrm{bal}}^{(t)}
=
w_{o,t}\mathcal{R}_{\mathrm{out}}
+
w_{r,t}\mathcal{R}_{\mathrm{rubric}}
+
w_{p,t}\mathcal{R}_{\mathrm{proc}}.
\label{eq:adaptive_reward_general}
\end{equation}

The main ProPO experiments use equal weighting, with
$w_{o,t}=w_{r,t}=w_{p,t}=1$.
To account for differences in historical reward fluctuations,
\texttt{ema\_std} assigns
$w_{j,t}=1/\hat{\sigma}_{j,t}$,
giving larger coefficients to reward components with smaller
estimated fluctuations.
The \texttt{ema\_var} variant instead uses
$w_{j,t}=1/\hat{\sigma}_{j,t}^{2}$,
which introduces stronger relative scaling.
The \texttt{soft\_var} variant adopts
$w_{j,t}=1/(1+\hat{\sigma}_{j,t}^{2})$
to provide a milder adjustment.

For visualization, we normalize the coefficients and report
the outcome-weight share:
\begin{equation}
\tilde{w}_{o,t}
=
\frac{w_{o,t}}
{w_{o,t}+w_{r,t}+w_{p,t}}.
\label{eq:normalized_outcome_weight}
\end{equation}
Under equal weighting, this share is $1/3$.

\subsection{Reward Weight Dynamics}
\label{app:reward_weight_dynamics}

Table~\ref{tab:reward_weight_dynamics} reports the reward coefficients
at selected optimization checkpoints.
Each entry gives $w_o:w_r:w_p$, corresponding to the Outcome,
Rubric, and Process rewards.

\begin{table}[!htbp]
    \centering
    \small
    \caption{
    Reward-weight dynamics under different balancing strategies.
    Each entry reports $w_o:w_r:w_p$ for the Outcome, Rubric,
    and Process rewards, respectively.
    }
    \label{tab:reward_weight_dynamics}

    \begin{tabular}{ccccc}
        \toprule
        \textbf{Step}
        & \textbf{Equal}
        & \textbf{\texttt{ema\_std}}
        & \textbf{\texttt{ema\_var}}
        & \textbf{\texttt{soft\_var}} \\
        \midrule
        10
        & $1.00{:}1.00{:}1.00$
        & $4.98{:}2.78{:}2.07$
        & $26.13{:}7.69{:}5.07$
        & $0.95{:}0.88{:}0.82$ \\
        20
        & $1.00{:}1.00{:}1.00$
        & $4.92{:}2.69{:}2.17$
        & $26.68{:}6.44{:}4.67$
        & $0.97{:}0.87{:}0.83$ \\
        30
        & $1.00{:}1.00{:}1.00$
        & $5.00{:}2.36{:}2.27$
        & $28.21{:}5.69{:}5.04$
        & $0.96{:}0.86{:}0.83$ \\
        40
        & $1.00{:}1.00{:}1.00$
        & $4.90{:}2.30{:}2.42$
        & $22.61{:}5.55{:}5.45$
        & $0.95{:}0.85{:}0.84$ \\
        50
        & $1.00{:}1.00{:}1.00$
        & $4.80{:}2.27{:}2.45$
        & $15.29{:}5.82{:}5.99$
        & $0.97{:}0.84{:}0.84$ \\
        60
        & $1.00{:}1.00{:}1.00$
        & $4.24{:}2.28{:}2.22$
        & $27.79{:}5.33{:}5.98$
        & $0.96{:}0.85{:}0.83$ \\
        \bottomrule
    \end{tabular}
\end{table}

\begin{figure}[!htbp]
    \centering

    \begin{subfigure}[t]{0.49\linewidth}
        \centering
        \includegraphics[width=\linewidth]{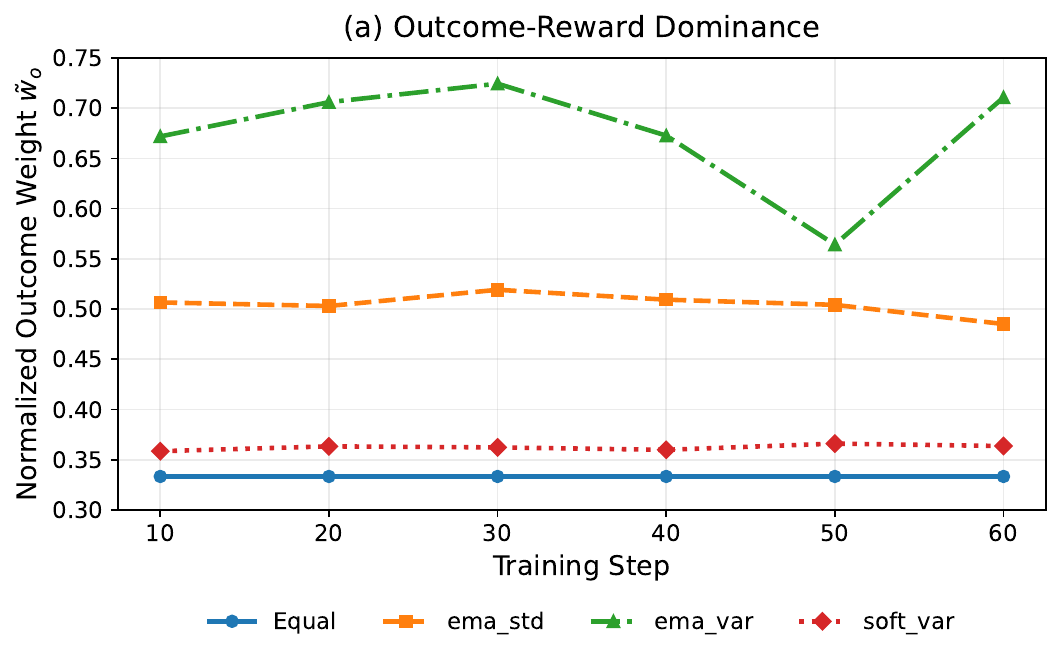}
        \caption{Normalized outcome-weight share.}
        \label{fig:outcome_weight}
    \end{subfigure}
    \hfill
    \begin{subfigure}[t]{0.49\linewidth}
        \centering
        \includegraphics[width=\linewidth]{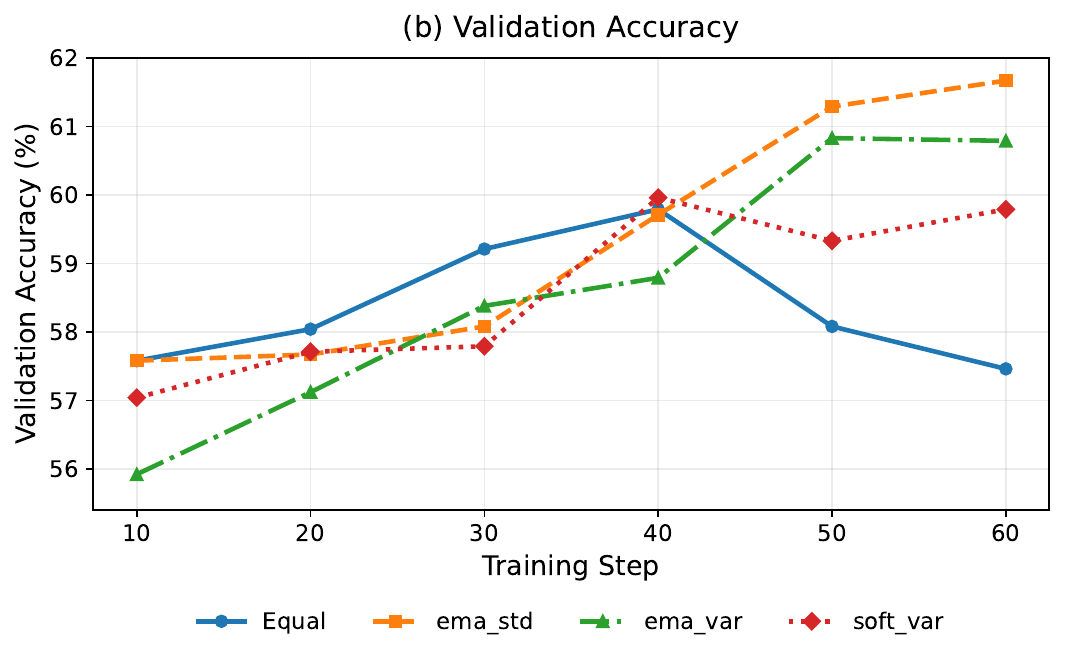}
        \caption{Validation accuracy during optimization.}
        \label{fig:reward_validation}
    \end{subfigure}

    \caption{
    Dynamics of adaptive reward balancing.
    \textbf{(a)} Normalized outcome-weight share under different
    balancing strategies.
    \textbf{(b)} Validation accuracy at the corresponding
    optimization checkpoints.
    }
    \label{fig:reward_balancing}
\end{figure}

Figure~\ref{fig:reward_balancing} visualizes the normalized
outcome-weight share and the corresponding validation accuracy.

The outcome reward receives the largest individual coefficient across
the adaptive strategies at all reported checkpoints.
For \texttt{ema\_std}, its normalized weight share remains approximately
one half, ranging from 0.485 to 0.519.
The stronger \texttt{ema\_var} strategy produces larger outcome-weight
shares, ranging from 0.564 to 0.724.
By contrast, \texttt{soft\_var} remains close to equal weighting,
with shares between 0.358 and 0.366.

These weights vary non-monotonically as the historical reward statistics
change. Thus, adaptive weighting does not correspond to a progressive
increase in the outcome coefficient.

\subsection{Validation Performance Dynamics}
\label{app:reward_validation_dynamics}

Table~\ref{tab:reward_validation_dynamics} compares validation accuracy
under the four weighting strategies.
The corresponding trajectories are shown in
Figure~\ref{fig:reward_validation}.

\begin{table}[!htbp]
    \centering
    \small
    \caption{
    Validation accuracy (\%) at different optimization checkpoints
    under different reward-balancing strategies.
    The highest value at each checkpoint is highlighted in bold.
    }
    \label{tab:reward_validation_dynamics}

    \begin{tabular}{ccccc}
        \toprule
        \textbf{Step}
        & \textbf{Equal}
        & \textbf{\texttt{ema\_std}}
        & \textbf{\texttt{ema\_var}}
        & \textbf{\texttt{soft\_var}} \\
        \midrule
        10 & \textbf{57.58} & \textbf{57.58} & 55.92 & 57.04 \\
        20 & \textbf{58.04} & 57.67 & 57.12 & 57.71 \\
        30 & \textbf{59.21} & 58.08 & 58.38 & 57.79 \\
        40 & 59.79 & 59.71 & 58.79 & \textbf{59.96} \\
        50 & 58.08 & \textbf{61.29} & 60.83 & 59.33 \\
        60 & 57.46 & \textbf{61.67} & 60.79 & 59.79 \\
        \bottomrule
    \end{tabular}
\end{table}

Equal weighting remains competitive at the earlier checkpoints,
achieving the highest accuracy at Steps~20 and~30.
At Step~40, it reaches 59.79\%, close to the 59.96\%
obtained by \texttt{soft\_var}.

The strategies diverge at later checkpoints.
Equal weighting decreases to 58.08\% at Step~50 and 57.46\%
at Step~60, whereas \texttt{ema\_std} reaches 61.29\%
and 61.67\%, respectively.
The \texttt{ema\_var} strategy reaches 60.83\% and 60.79\%
at the same checkpoints.

At the final reported checkpoint, \texttt{ema\_std} achieves the
highest validation accuracy, exceeding equal weighting by
4.21 percentage points.
The \texttt{soft\_var} strategy yields a smaller improvement,
reaching 59.79\%.

Equal weighting remains competitive during early optimization, but its
validation performance declines at later checkpoints. Adaptive weighting
assigns a larger relative weight to the outcome reward and achieves better
later-stage validation performance. These results suggest that emphasizing
the outcome reward may help alleviate conflicts among reward dimensions
and improve validation performance.The adaptive variants are evaluated in this
supplementary analysis, while the main ProPO results use the equal-weight
additive objective.

\FloatBarrier

\FloatBarrier

\section{Per-Step Latency and Training Dynamics}
\label{app:efficiency}

This appendix supplements the computational efficiency analysis. We first break down ProPO's per-step
latency and report the time spent on its major components and their
respective proportions. We then examine the evolution of reward signals
and downstream accuracy across the six benchmarks during training.


\subsection{Per-Step Latency Breakdown}
\label{app:latency_breakdown}

To quantify the computational cost of supervising the optimization process
within trajectories, we profile individual GRPO optimization steps under
the main experimental configuration on $8\times$A100 GPUs.
One ProPO optimization step takes approximately 483 seconds
(8.05 minutes) on average. This measurement characterizes a single
optimization step, whereas the total runtime in
Table~\ref{tab:efficiency_compact} aggregates the prescribed runs across
all six benchmarks under fixed experimental settings.

Table~\ref{tab:latency_breakdown} reports the separately measured costs
of historical trajectory reflection, outcome reward evaluation, and
rubric/process reward evaluation. All percentages are computed relative
to the full step latency.

\begin{table}[H]
    \centering
    \small
    \setlength{\tabcolsep}{6pt}
    \renewcommand{\arraystretch}{1.10}
    \caption{
    Average latency breakdown of one ProPO GRPO optimization step.
    Fractions are computed relative to the full step latency of 483 seconds.
    The remaining time is reported as an aggregate because its components
    were not separately profiled.
    }
    \label{tab:latency_breakdown}
    \begin{tabular}{lcc}
        \toprule
        \textbf{Component}
        & \textbf{Latency}
        & \textbf{Fraction of Step} \\
        \midrule

        Historical trajectory reflection
        & 151 s
        & 31.3\% \\

        Outcome reward evaluation
        & 98 s
        & 20.3\% \\

        Rubric + process reward evaluation
        & $\sim$15 s
        & 3.1\% \\

        \midrule

        Profiled component subtotal
        & $\sim$264 s
        & 54.7\% \\

        Remaining time
        & $\sim$219 s
        & 45.3\% \\

        \midrule

        \textbf{Full optimization step}
        & \textbf{483 s}
        & \textbf{100\%} \\

        \bottomrule
    \end{tabular}
\end{table}

Historical trajectory reflection is the largest separately measured
component, requiring 151 seconds per step (31.3\%). Outcome reward
evaluation takes 98 seconds (20.3\%) and involves executing candidate
prompts through the surrogate environment. Together, these components
account for approximately 51.6\% of the full step latency.

In comparison, jointly evaluating the Adaptive Rubric Reward
$\mathcal{R}_{\mathrm{rubric}}$ and Process Logic Reward
$\mathcal{R}_{\mathrm{proc}}$ takes approximately 15 seconds, or 3.1\%
of the full step. Thus, the judge evaluations that provide instance-level
rubric guidance and explicit supervision of optimization trajectories
constitute a relatively small fraction of the measured step latency.

The separately profiled components account for approximately 264 seconds
(54.7\%). The remaining 219 seconds (45.3\%) are not decomposed further
and are therefore not attributed to any individual module.


\subsection{Training Dynamics}
\label{appendix:training_dynamics}

We examine training dynamics through the evolution of reward signals
and downstream accuracy. All curves and results in this subsection
are obtained using random seed 1.

\paragraph{Reward Evolution.}

\begin{figure}[htbp]
    \centering
    \includegraphics[width=\textwidth]{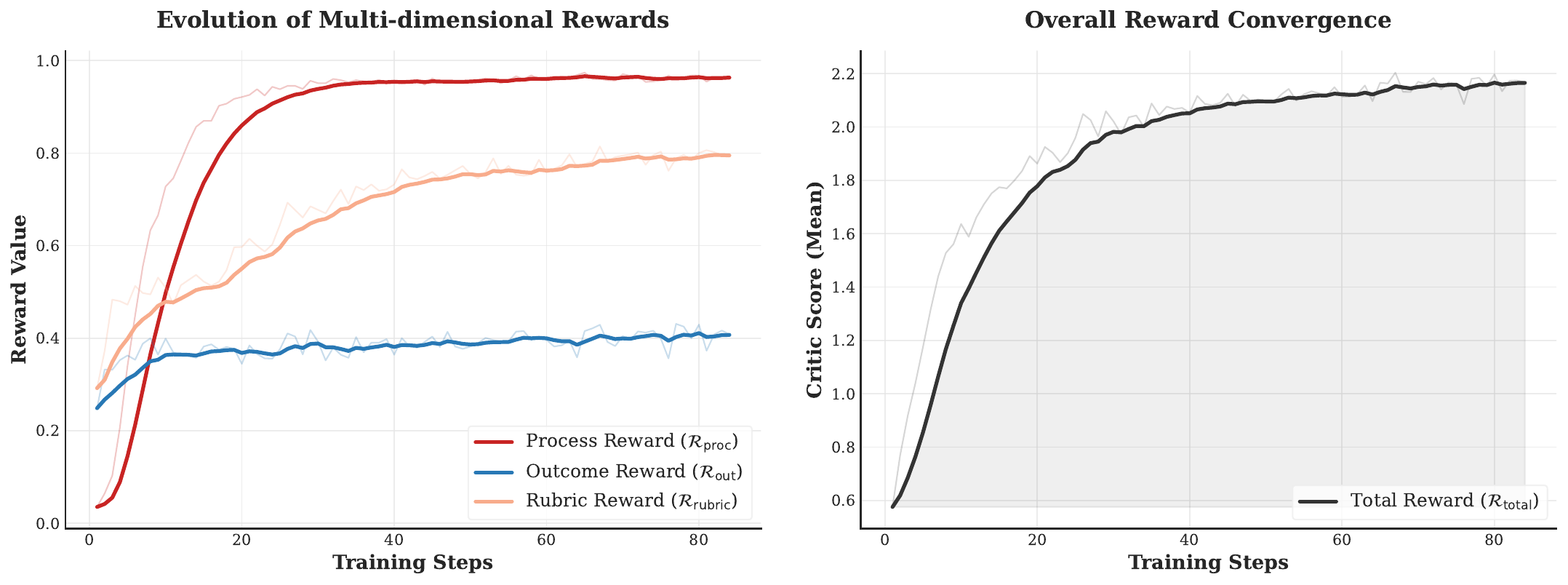} 
    \caption{Training dynamics over optimization steps. \textbf{(Left)} The evolutionary trajectories of individual reward components: Process Reward ($\mathcal{R}_{\text{proc}}$), Outcome Reward ($\mathcal{R}_{\text{out}}$), and Rubric Reward ($\mathcal{R}_{\text{rubric}}$). \textbf{(Right)} The overall reward convergence, indicated by the mean critic score ($\mathcal{R}_{\text{total}}$).}
    \label{fig:training_dynamics_rewards}
\end{figure}

Figure~\ref{fig:training_dynamics_rewards} presents the evolution of
the Outcome Reward $\mathcal{R}_{\mathrm{out}}$, Adaptive Rubric Reward
$\mathcal{R}_{\mathrm{rubric}}$, and Process Logic Reward
$\mathcal{R}_{\mathrm{proc}}$, together with the mean total reward
$\mathcal{R}_{\mathrm{total}}$.

As illustrated in Figure \ref{fig:training_dynamics_rewards} (Left), the three reward components exhibit distinct yet complementary optimization trajectories. Notably, the Process Reward ($\mathcal{R}_{\text{proc}}$) starts near zero, reflecting the initial difficulty the policy model faces in generating logically coherent and complete reasoning steps. However, driven by our dense reward formulation, it experiences a dramatic and steep ascent within the first 20 steps, quickly plateauing near the maximum value of 1.0. This indicates that the model rapidly acquires the capability to maintain a rigorous, closed-loop logical process. Concurrently, the Rubric Reward ($\mathcal{R}_{\text{rubric}}$) demonstrates a steady, continuous climb from approximately 0.3 to 0.8, showing the model's progressive alignment with structural and formatting constraints. The Outcome Reward ($\mathcal{R}_{\text{out}}$) maintains a stable and moderate growth, providing a consistent baseline signal for ultimate task correctness.

Figure \ref{fig:training_dynamics_rewards} (Right) presents the overall Critic Score (Mean), which acts as a proxy for the Total Reward ($\mathcal{R}_{\text{total}}$). The curve displays a smooth, monotonically increasing trend with low variance, confirming the high stability of the training process.

\paragraph{Benchmark Performance During Training.}

\begin{figure}[!htbp]
    \centering

    \begin{subfigure}[b]{0.32\linewidth}
        \centering
        \includegraphics[width=\linewidth]{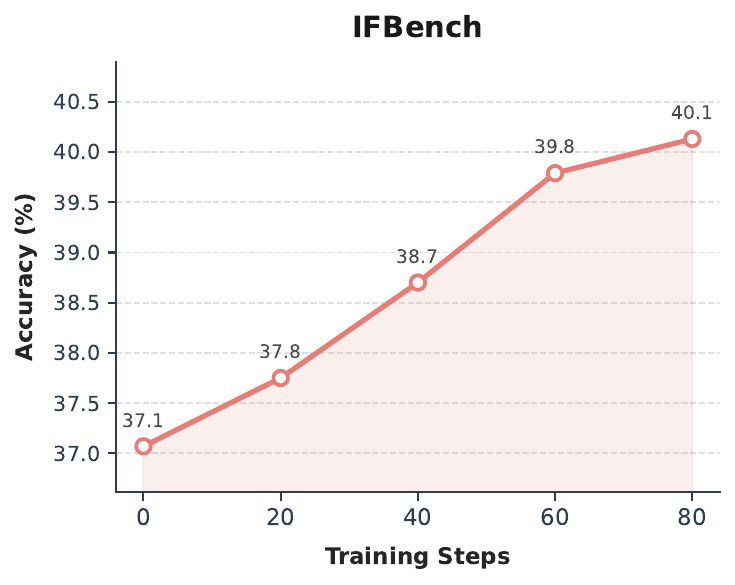}
        \caption{IFBench}
    \end{subfigure}
    \hfill
    \begin{subfigure}[b]{0.32\linewidth}
        \centering
        \includegraphics[width=\linewidth]{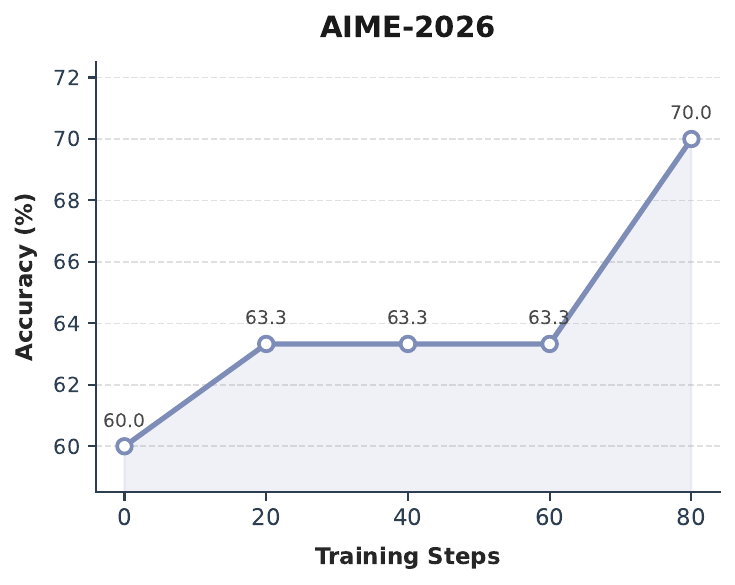}
        \caption{AIME-2026}
    \end{subfigure}
    \hfill
    \begin{subfigure}[b]{0.32\linewidth}
        \centering
        \includegraphics[width=\linewidth]{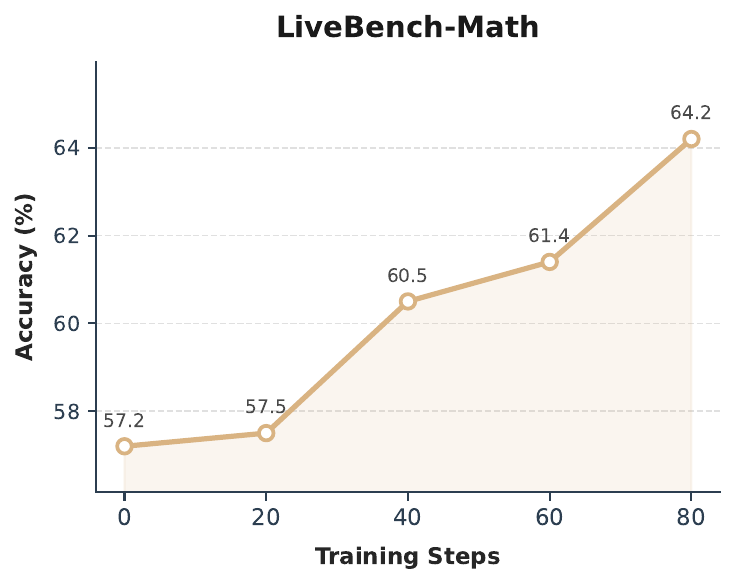}
        \caption{LiveBench-Math}
    \end{subfigure}

    \vspace{1.5mm}

    \begin{subfigure}[b]{0.32\linewidth}
        \centering
        \includegraphics[width=\linewidth]{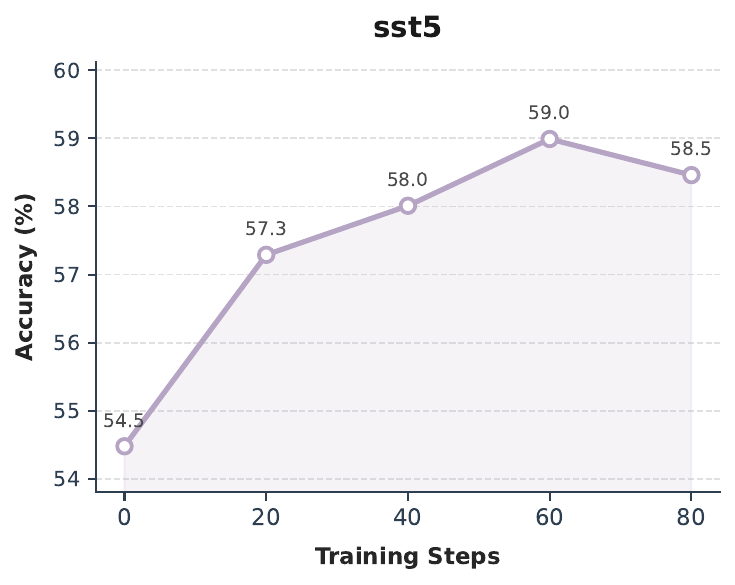}
        \caption{SST-5}
    \end{subfigure}
    \hfill
    \begin{subfigure}[b]{0.32\linewidth}
        \centering
        \includegraphics[width=\linewidth]{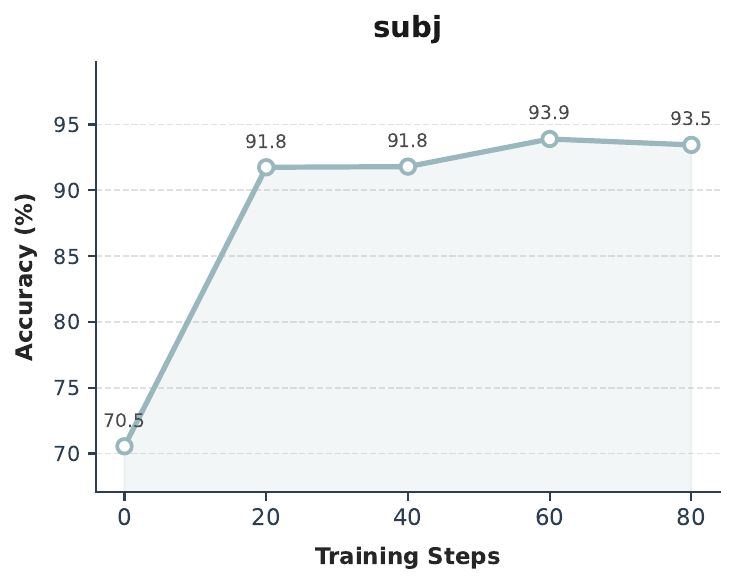}
        \caption{Subj}
    \end{subfigure}
    \hfill
    \begin{subfigure}[b]{0.32\linewidth}
        \centering
        \includegraphics[width=\linewidth]{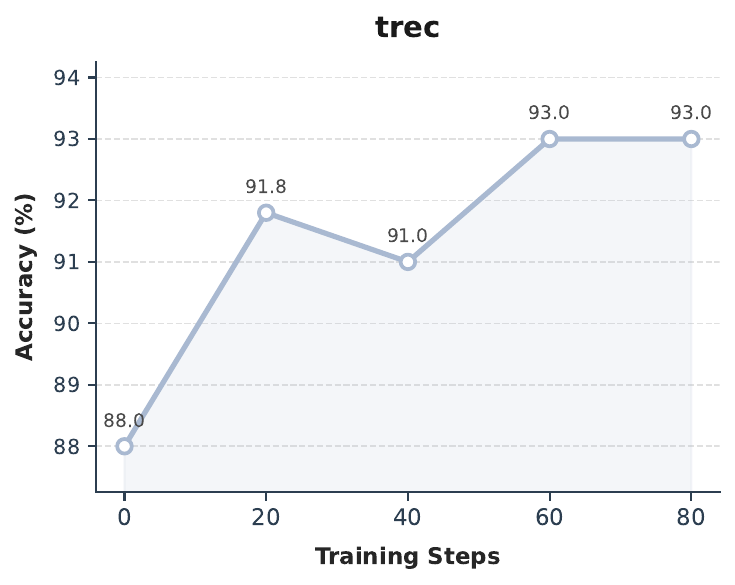}
        \caption{TREC}
    \end{subfigure}

    \caption{
    Downstream accuracy during prompt optimization with random seed 1.
    The six panels cover instruction following (IFBench), mathematical
    reasoning (AIME-2026 and LiveBench-Math), and text classification
    (SST-5, Subj, and TREC).
    }
    \label{fig:app_all_datasets_steps}
\end{figure}

To provide a granular view of how these reward dynamics translate into actual task performance, Figure \ref{fig:app_all_datasets_steps} details the accuracy evolution on each individual dataset across different training steps (from SFT at step 0 to the final model at 80 steps). Notably, across various domains—ranging from mathematical reasoning (AIME, LiveBench-Math) to classification (sst5, subj, trec) and instruction following (IFBench)—the model consistently demonstrates a steady upward trend. A breakthrough improvement in downstream task accuracy directly coincides with the stable growth of the process and rubric rewards during the initial stages.

Crucially, from a cost-effectiveness perspective, the model reaches a steady performance plateau in roughly 80 optimization steps. Compared to traditional search algorithms or sparse-reward RL paradigms that rely heavily on prolonged black-box trial-and-error, our approach demonstrates a good return on compute investment.

\FloatBarrier


\FloatBarrier

\section{Robustness and Performance Across Model Configurations}
\label{appendix:robustness}

The main experiments instantiate ProPO with Qwen3-8B as the prompt
optimization policy and Qwen3-32B as the reward judge. We further
examine its robustness to model choices and its effectiveness across
different task types from three complementary perspectives.

First, we vary the reward judge while keeping the remaining optimization
pipeline unchanged to assess sensitivity to the evaluator.
Second, we apply ProPO to policy backbones from different model families
and parameter scales to evaluate its applicability beyond the default
Qwen3-8B policy. Finally, we examine benchmark-level performance for
each backbone to determine whether improvements extend across
instruction following, mathematical reasoning, and text classification.


\subsection{Judge Model Sensitivity}
\label{appendix:judge_sensitivity}

ProPO employs LLM-based evaluation to construct semantic and process-level
supervision through the Adaptive Rubric Reward and Process Logic Reward. This
raises a natural question: to what extent does the final optimization
performance depend on the choice of reward judge?

To investigate this issue, we replace the default Qwen3-32B judge with two
alternative evaluators while keeping the remaining optimization pipeline
unchanged: Qwen3-8B and GPT-4.1-mini. The prompt templates used for rubric
construction and reward evaluation are provided in
Appendix~\ref{appendix:prompt_templates}, ensuring that the evaluation protocol
remains consistent across judge choices.

Table~\ref{tab:judge_sensitivity} reports the results across all six
benchmarks. All values are averaged over three random seeds and reported as
mean $\pm$ standard deviation.

\begin{table}[!htbp]
    \centering
    \scriptsize
    \setlength{\tabcolsep}{3.5pt}
    \renewcommand{\arraystretch}{1.08}

    \caption{
    Sensitivity of ProPO to the reward judge.
    Results are accuracy (\%) reported as mean $\pm$ standard deviation over
    three random seeds. Qwen3-32B is the default judge used in the main
    experiments.
    }
    \label{tab:judge_sensitivity}

    \resizebox{\linewidth}{!}{
    \begin{tabular}{lccccccc}
        \toprule
        \textbf{Judge Model}
        & \textbf{IFBench}
        & \textbf{AIME}
        & \textbf{LBench}
        & \textbf{SST-5}
        & \textbf{Subj}
        & \textbf{TREC}
        & \textbf{Avg.} \\
        \midrule

        Qwen3-8B
        & $38.20{\pm}0.70$
        & $62.22{\pm}1.57$
        & $61.17{\pm}0.78$
        & $56.76{\pm}0.53$
        & $94.32{\pm}0.16$
        & $91.07{\pm}0.29$
        & 67.29 \\

        Qwen3-32B (default)
        & $40.59{\pm}0.43$
        & $\mathbf{71.11{\pm}1.57}$
        & $\mathbf{63.93{\pm}0.78}$
        & $58.71{\pm}0.46$
        & $93.87{\pm}0.52$
        & $93.20{\pm}0.29$
        & 70.24 \\

        GPT-4.1-mini
        & $\mathbf{41.72{\pm}1.13}$
        & $70.00{\pm}2.72$
        & $63.10{\pm}0.14$
        & $\mathbf{60.30{\pm}0.04}$
        & $\mathbf{95.67{\pm}0.18}$
        & $\mathbf{93.22{\pm}0.38}$
        & $\mathbf{70.67}$ \\

        \bottomrule
    \end{tabular}
    }
\end{table}

ProPO remains effective across substantially different judge models. Even
with the smaller Qwen3-8B evaluator, the framework achieves 67.29\% average
accuracy, indicating that useful trajectory-level supervision does not depend
on a specific large judge.

The two stronger evaluation settings produce similar aggregate performance:
Qwen3-32B reaches 70.24\% average accuracy, while GPT-4.1-mini reaches
70.67\%, a difference of only 0.43 percentage points. Moreover, no single
judge uniformly dominates across all tasks. Qwen3-32B performs better on
AIME and LBench, whereas GPT-4.1-mini achieves higher scores on IFBench and
the three classification benchmarks.

These results suggest that judge choice affects the precision of individual
reward signals, but the overall effectiveness of ProPO is robust across
different evaluators. The performance gains therefore cannot be attributed
solely to the particular Qwen3-32B judge adopted in the main experiments.


\subsection{Performance Across Policy Backbones}
\label{appendix:backbone_generalization}
\begin{table}[!htbp]
    \centering
    \scriptsize
    \setlength{\tabcolsep}{2.7pt}
    \renewcommand{\arraystretch}{1.08}

    \caption{
    Benchmark-level performance of ProPO across different policy backbones.
    \textit{Base} denotes the original model without ProPO optimization.
    Results are accuracy (\%) reported as mean $\pm$ standard deviation over
    three random seeds.
    }
    \label{tab:backbone_generalization}

    \resizebox{\linewidth}{!}{
    \begin{tabular}{lccccccc}
        \toprule
        \textbf{Policy Backbone}
        & \textbf{IFBench}
        & \textbf{AIME}
        & \textbf{LBench}
        & \textbf{SST-5}
        & \textbf{Subj}
        & \textbf{TREC}
        & \textbf{Avg.} \\
        \midrule

        Qwen3-8B (Base)
        & $33.55{\pm}0.97$
        & $57.78{\pm}1.57$
        & $54.67{\pm}0.26$
        & $54.31{\pm}0.51$
        & $68.17{\pm}0.08$
        & $85.40{\pm}0.33$
        & 58.98 \\

        \textbf{Qwen3-8B (ProPO)}
        & $\mathbf{40.59{\pm}0.43}$
        & $\mathbf{71.11{\pm}1.57}$
        & $\mathbf{63.93{\pm}0.78}$
        & $\mathbf{58.71{\pm}0.46}$
        & $\mathbf{93.87{\pm}0.52}$
        & $\mathbf{93.20{\pm}0.29}$
        & $\mathbf{70.24}$ \\

        \midrule

        Qwen3-4B (Base)
        & $35.93{\pm}0.43$
        & $14.45{\pm}3.14$
        & $57.17{\pm}1.50$
        & $54.26{\pm}0.22$
        & $74.28{\pm}0.02$
        & $86.13{\pm}0.58$
        & 53.70 \\

        \textbf{Qwen3-4B (ProPO)}
        & $\mathbf{40.33{\pm}0.46}$
        & $\mathbf{64.44{\pm}1.57}$
        & $\mathbf{63.47{\pm}1.58}$
        & $\mathbf{58.35{\pm}0.23}$
        & $\mathbf{93.77{\pm}0.13}$
        & $\mathbf{92.60{\pm}0.16}$
        & $\mathbf{68.83}$ \\

        \midrule

        Llama3.1-8B (Base)
        & $35.48{\pm}1.12$
        & $51.11{\pm}5.66$
        & $57.63{\pm}0.80$
        & $54.73{\pm}0.15$
        & $71.24{\pm}0.07$
        & $68.67{\pm}0.74$
        & 56.48 \\

        \textbf{Llama3.1-8B (ProPO)}
        & $\mathbf{43.65{\pm}1.54}$
        & $\mathbf{75.56{\pm}3.14}$
        & $\mathbf{61.67{\pm}1.01}$
        & $\mathbf{58.67{\pm}0.05}$
        & $\mathbf{93.80{\pm}0.19}$
        & $\mathbf{92.93{\pm}0.25}$
        & $\mathbf{71.05}$ \\

        \midrule

        Llama3.2-3B (Base)
        & $29.82{\pm}1.31$
        & $54.44{\pm}1.57$
        & $57.57{\pm}0.75$
        & $53.44{\pm}0.41$
        & $76.27{\pm}0.33$
        & $30.47{\pm}1.46$
        & 50.34 \\

        \textbf{Llama3.2-3B (ProPO)}
        & $\mathbf{39.57{\pm}0.32}$
        & $\mathbf{64.44{\pm}3.14}$
        & $\mathbf{59.63{\pm}0.86}$
        & $\mathbf{55.43{\pm}0.26}$
        & $\mathbf{88.65{\pm}0.12}$
        & $\mathbf{91.73{\pm}0.50}$
        & $\mathbf{66.58}$ \\

        \bottomrule
    \end{tabular}
    }
\end{table}

We provide detailed benchmark-level results for the cross-backbone evaluation
reported in the main text. We evaluate ProPO with four policy backbones from
two model families and different parameter scales: Qwen3-8B, Qwen3-4B,
Llama3.1-8B, and Llama3.2-3B. For each backbone, \textit{Base} denotes the
original model evaluated directly without ProPO optimization.

As shown in Table~\ref{tab:backbone_generalization}, ProPO improves the average
performance of all four policy backbones. Qwen3-8B improves from 58.98\% to
70.24\% ($+11.26$), Qwen3-4B from 53.70\% to 68.83\% ($+15.13$),
Llama3.1-8B from 56.48\% to 71.05\% ($+14.57$), and Llama3.2-3B from
50.34\% to 66.58\% ($+16.24$).

The improvements are observed across both Qwen and Llama families and across
different parameter scales. Moreover, ProPO improves every benchmark for all
four evaluated backbones, indicating that its effectiveness is not restricted
to the default Qwen3-8B policy model.


\subsection{Task-Level Performance Analysis}
\label{appendix:task_generalization}

To further validate the robustness and applicability of our proposed framework, we evaluate its cross-task generalization capabilities and scalability across different model architectures and parameter scales.

\begin{figure}[!htbp]
    \centering

    \begin{minipage}[t]{0.48\linewidth}
        \centering
        \includegraphics[
            width=0.62\linewidth
        ]{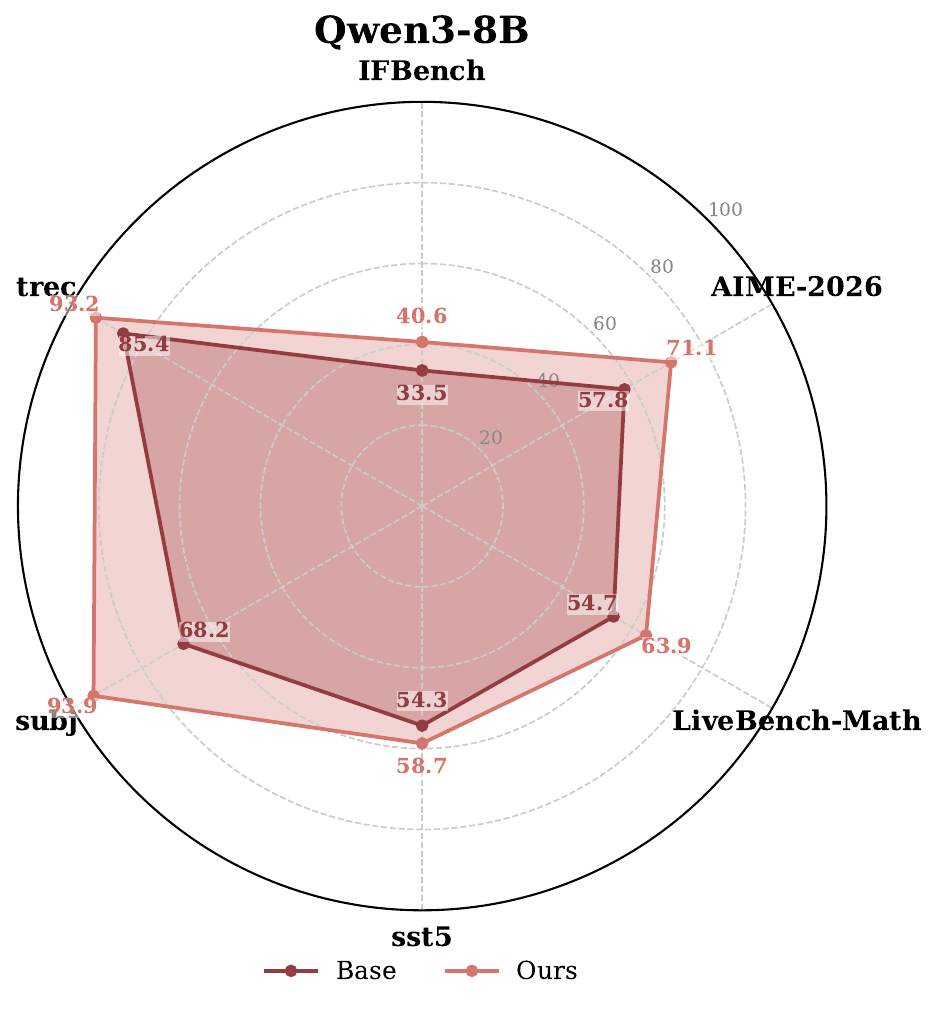}
        \vspace{-1.5mm}

        {\scriptsize (a) Qwen3-8B}
    \end{minipage}
    \hfill
    \begin{minipage}[t]{0.48\linewidth}
        \centering
        \includegraphics[
            width=0.62\linewidth
        ]{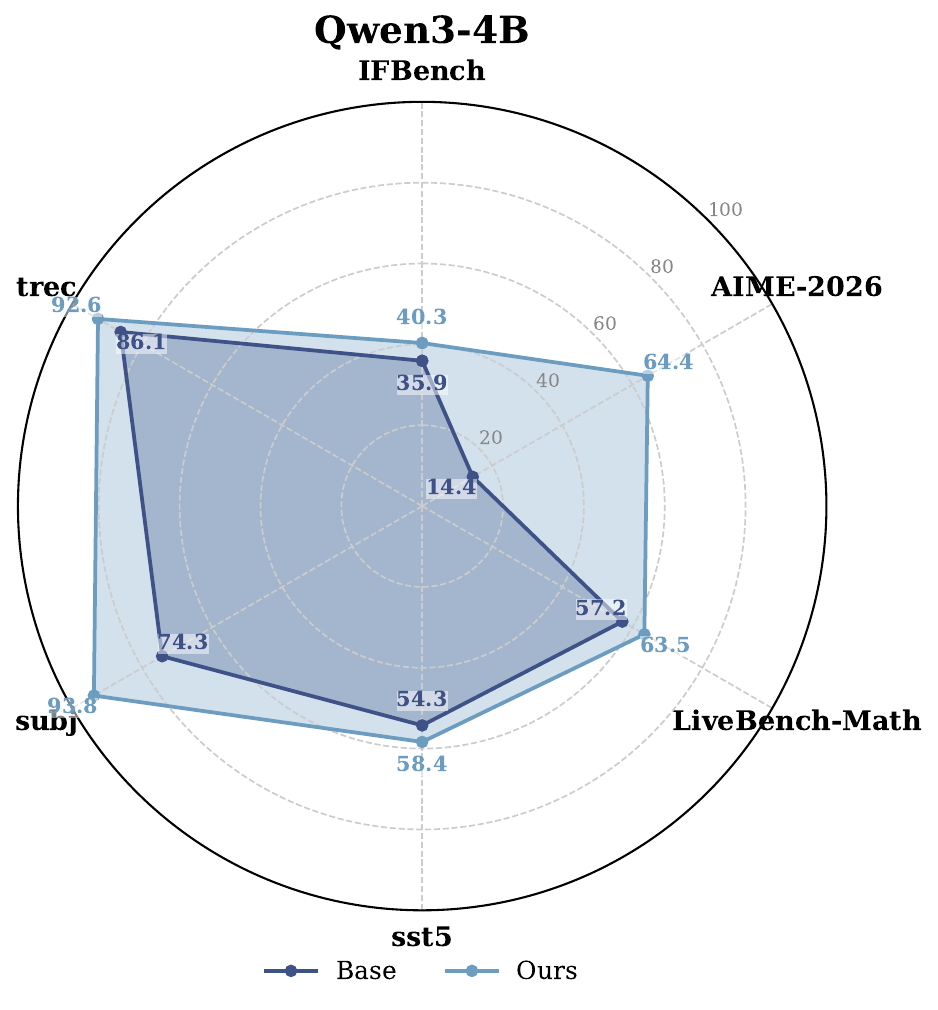}
        \vspace{-1.5mm}

        {\scriptsize (b) Qwen3-4B}
    \end{minipage}

    \vspace{0.5mm}

    \begin{minipage}[t]{0.48\linewidth}
        \centering
        \includegraphics[
            width=0.62\linewidth
        ]{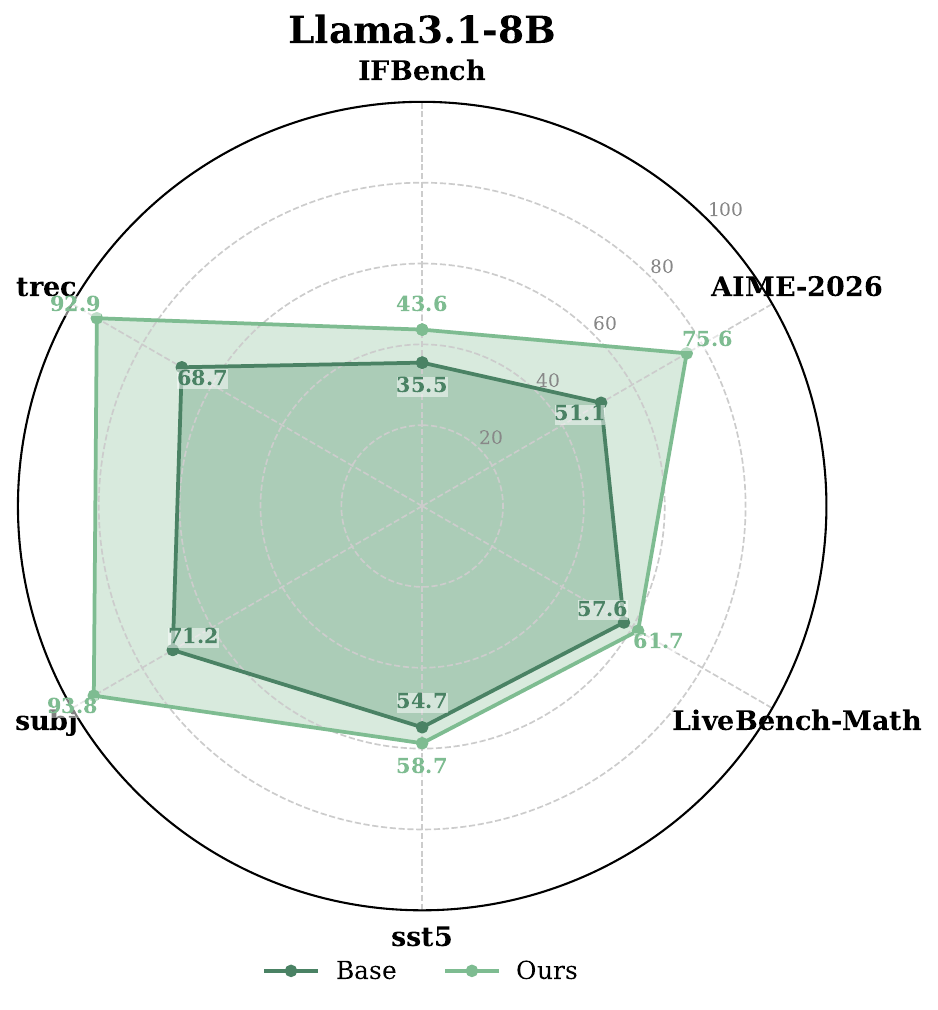}
        \vspace{-1.5mm}

        {\scriptsize (c) Llama3.1-8B}
    \end{minipage}
    \hfill
    \begin{minipage}[t]{0.48\linewidth}
        \centering
        \includegraphics[
            width=0.62\linewidth
        ]{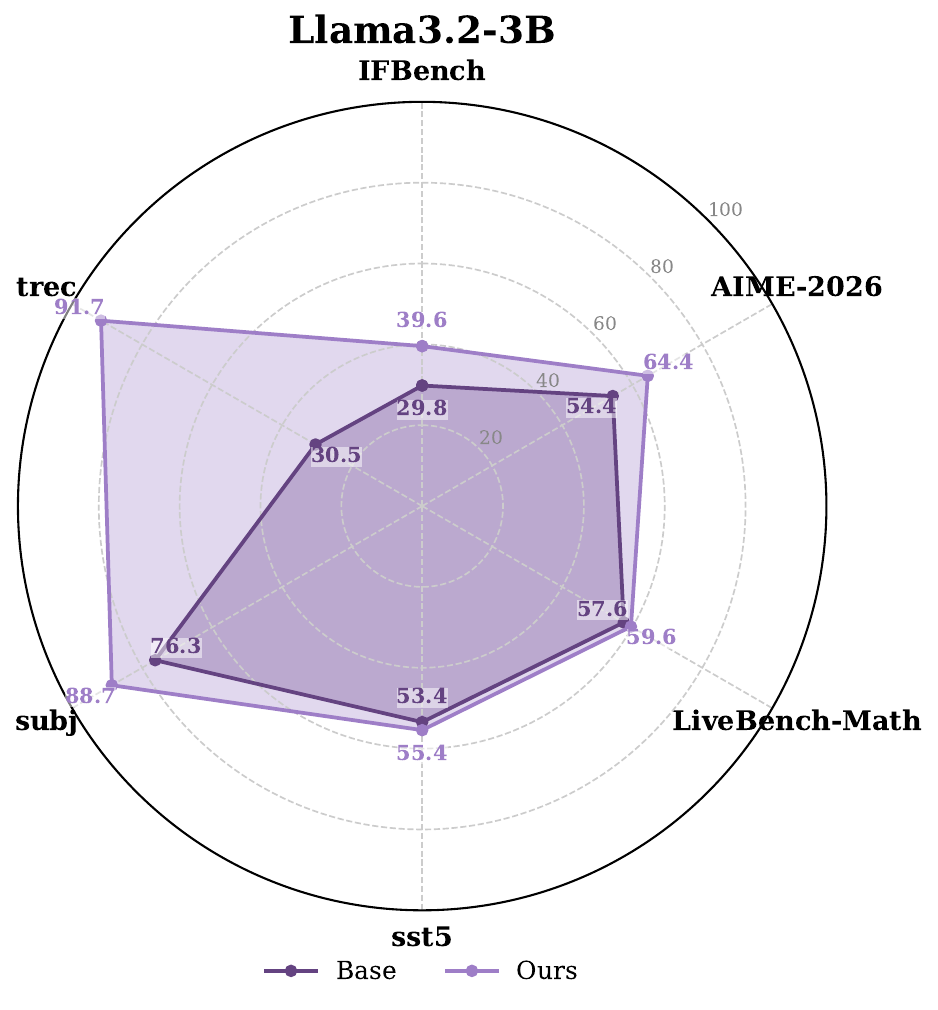}
        \vspace{-1.5mm}

        {\scriptsize (d) Llama3.2-3B}
    \end{minipage}

    \caption{
    Comprehensive performance comparison across four distinct base models. The radar charts demonstrate that our method (outer polygons) achieves balanced and superior enhancements across instruction following, mathematical reasoning, and text classification tasks compared to the unoptimized base models (inner polygons). The consistent expansion across different parameter scales also verifies the robust scalability of our framework.
    }
    \label{fig:backbone_radar}
\end{figure}

Existing automatic prompt optimization (APO) methods frequently suffer from overfitting or search biases, often prioritizing a specific domain (e.g., mathematical deduction) at the expense of others (e.g., strict format constraints or textual classification). To demonstrate that our method overcomes this limitation, Figure \ref{fig:backbone_radar} visualizes the performance footprints of four distinct base models (Llama 3.2 3B, Qwen 3 4B, Llama 3.1 8B, and Qwen 3 8B) before and after optimization.

The radar charts clearly illustrate that the unoptimized base models (inner polygons) exhibit varying degrees of capability skewness. For instance, smaller base models may struggle significantly with complex classification or reasoning tasks. In contrast, our framework (outer polygons) successfully drives a balanced and comprehensive performance expansion across all six datasets. 

Crucially, regardless of the underlying model architecture (LLaMA vs. Qwen) or parameter size (from 3B to 8B), the optimized prompts consistently yield substantial improvements in mathematical reasoning (AIME, LiveBench-Math), instruction following (IFBench), and text classification (sst5, subj, trec). Notably, models with larger parameter scales (e.g., the 8B variants) exhibit even broader outer polygons, indicating a higher utilization efficiency of the multi-dimensional reward signals. This consistent, omnidirectional outward expansion not only confirms the exceptional cross-domain transferability of our method but also highlights its robust scalability across diverse frontier LLMs.

\FloatBarrier

\flushbottom

\section{Optimization Behavior Analysis}
\label{app:optimization_behavior}

Beyond evaluating the final optimization performance, we further investigate
the optimization dynamics of ProPO during recursive prompt refinement.
Specifically, we analyze whether the policy maintains a diverse optimization
space throughout training or gradually collapses into a limited set of editing
behaviors.

Since ProPO performs discrete prompt optimization through action selection,
the evolution of optimization actions provides a direct perspective on the
exploration behavior of the learned optimizer. We therefore analyze the
distribution of different prompt editing operations across optimization steps.

\subsection{Action Distribution Across Optimization Steps}
\label{app:action_distribution}

During prompt optimization, the policy can select different refinement
operations, including adding informative examples
($\mathrm{ADD\_EXAMPLE}$), introducing explicit format constraints
($\mathrm{ADD\_FORMAT\_CONSTRAINT}$), clarifying task intent
($\mathrm{CLARIFY\_INTENT}$), and removing ambiguity
($\mathrm{REMOVE\_AMBIGUITY}$).

\begin{figure}[!htbp]
    \centering
    \includegraphics[width=0.8\linewidth]{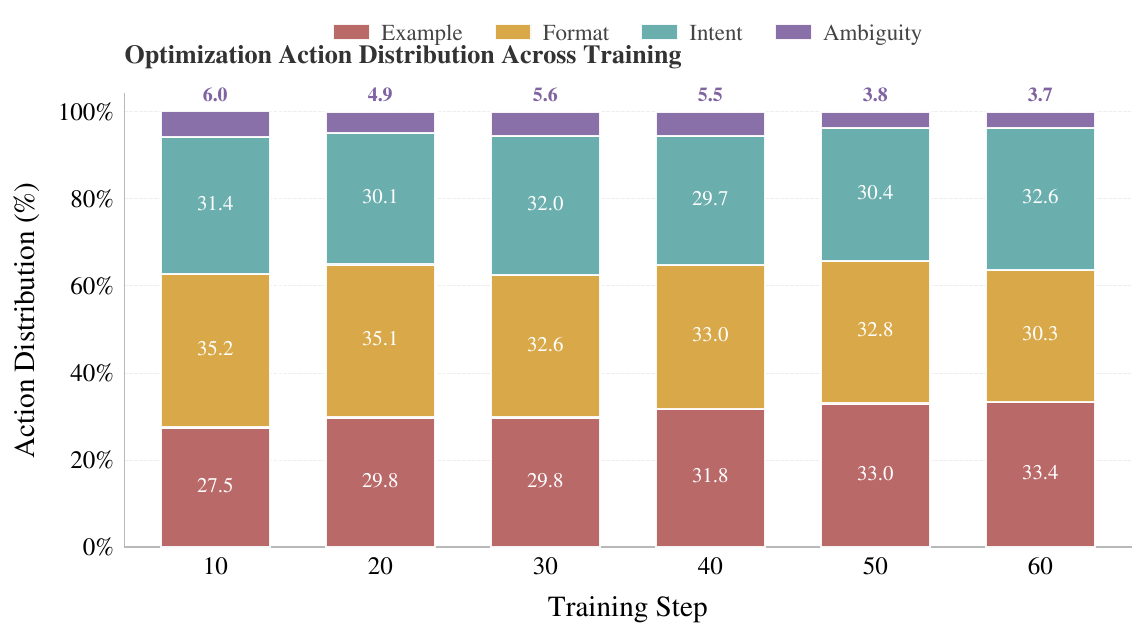}
    \caption{
    Evolution of action distributions during ProPO optimization.
    The optimizer maintains diverse refinement behaviors throughout training,
    while gradually adjusting the preference toward more effective prompt
    editing operations.
    }
    \label{fig:action_distribution}
\end{figure}

Figure~\ref{fig:action_distribution} illustrates the evolution of action
selection probabilities during GRPO optimization.

As shown in Figure~\ref{fig:action_distribution}, ProPO does not exhibit
severe action-space collapse during optimization. The policy continues to
select multiple types of refinement operations throughout training rather
than converging to a single dominant editing strategy.

In particular, the probabilities of
$\mathrm{ADD\_EXAMPLE}$ and $\mathrm{CLARIFY\_INTENT}$ remain relatively stable
across optimization steps, indicating that the optimizer continues exploring
both example-based and semantic refinement strategies. Meanwhile,
$\mathrm{REMOVE\_AMBIGUITY}$ maintains a smaller but non-negligible proportion,
suggesting that the optimizer preserves the capability to perform targeted
corrections instead of abandoning less frequent operations.

Interestingly, the distribution gradually shifts during optimization:
$\mathrm{ADD\_EXAMPLE}$ increases from 27.5\% at step 10 to 33.4\% at step 60,
while $\mathrm{ADD\_FORMAT\_CONSTRAINT}$ decreases from 35.2\% to 30.3\%.
This indicates that the optimizer progressively discovers more effective
refinement patterns instead of uniformly exploring all possible operations.

\subsection{Analysis of Action Collapse}
\label{app:action_collapse}

A potential failure mode of recursive prompt optimization is action collapse,
where the optimizer repeatedly applies a single type of modification and loses
the ability to explore alternative refinement strategies.

To quantify this phenomenon, we analyze the action distribution throughout
training. A collapsed optimizer would exhibit an increasing concentration on a
single operation, causing other refinement behaviors to disappear.

However, the observed action distributions demonstrate that ProPO maintains a
balanced optimization space. Even after 60 optimization steps, the dominant
action $\mathrm{ADD\_EXAMPLE}$ accounts for only 33.4\% of all decisions, while
the remaining three operations collectively contribute more than 66\%.
Therefore, the optimizer does not converge to a single heuristic pattern.

This behavior suggests that ProPO learns a flexible optimization policy rather
than memorizing a fixed prompt editing strategy. The maintained diversity of
optimization actions enables the optimizer to address heterogeneous failure
patterns across different tasks and prevents premature convergence to
suboptimal refinement behaviors.

\section{Detailed Analysis of Rubric Granularity}
\label{appendix:rubrics}

\begin{figure}[h]
  \centering
  \includegraphics[width=0.98\textwidth]{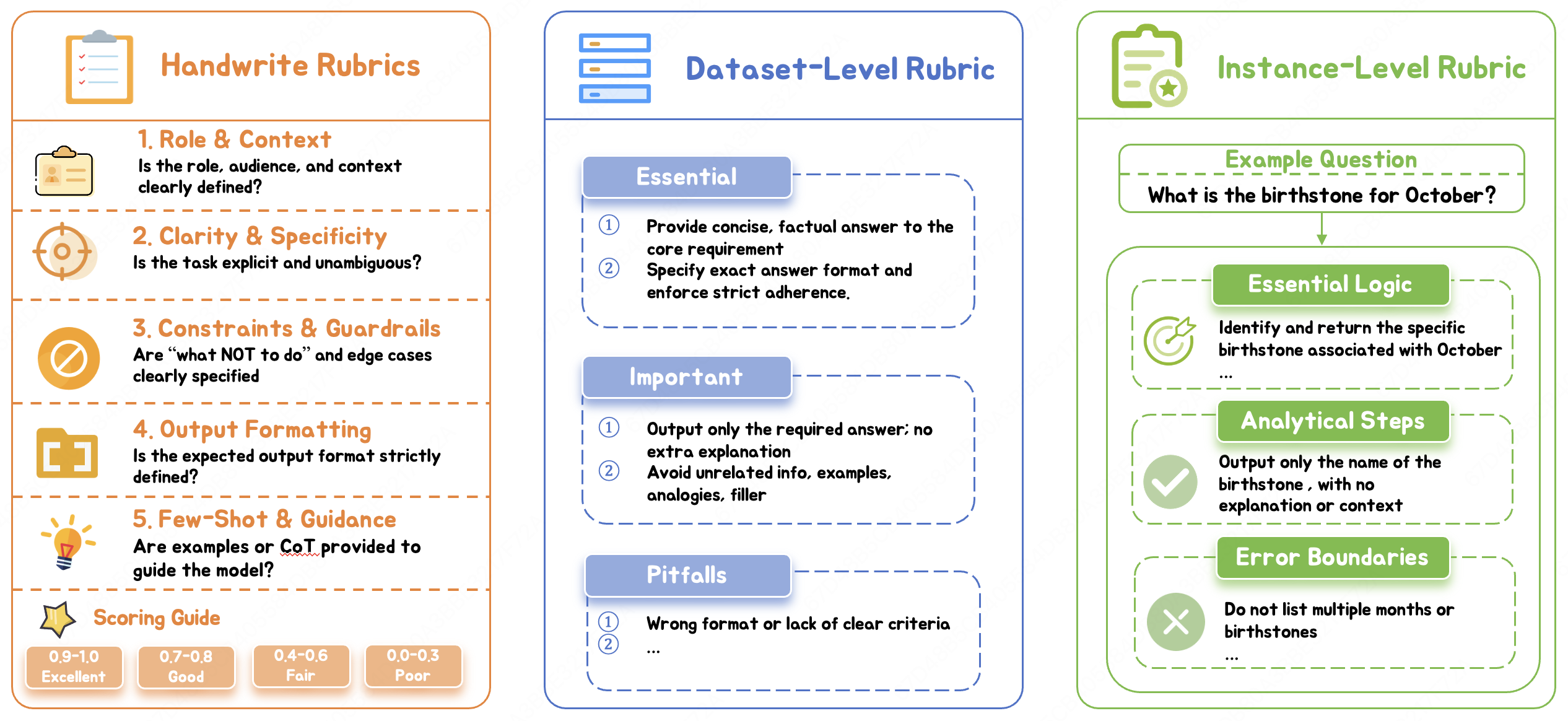}
  \caption{A comparative illustration of three rubric granularities. Handcrafted rubrics rely on generic heuristics, dataset-level rubrics provide global task rules but ignore intra-dataset heterogeneity, whereas our instance-level rubrics adaptively generate tailored essential logic, analytical steps, and strict error boundaries for each specific query.}
  \label{fig:rubric_comparison}
\end{figure}

To elucidate the crucial role of rubric granularity in trajectory-driven prompt optimization, we provide a detailed visual and theoretical comparison of three distinct rubric design paradigms: handcrafted rubrics, dataset-level rubrics, and our proposed instance-level rubrics. As illustrated in Figure \ref{fig:rubric_comparison}, the granularity of the evaluation criteria fundamentally dictates the efficacy of the reward signal during the reinforcement learning phase.

Handcrafted rubrics rely on highly generalized, task-agnostic heuristics, such as checking for role clarity or constraint specificity. While universally applicable, they fail to provide concrete semantic grounding for the target task, leading to high variance and noise when utilized as a reward signal by a judge model. Dataset-level rubrics improve upon this by establishing global, task-specific guidelines, such as mandating concise factual answers or prohibiting extraneous explanations. However, this approach inherently assumes homogeneous reasoning patterns across the entire dataset. In complex optimization scenarios, relying on a static global rubric inevitably introduces semantic misalignment, as it cannot capture or penalize the idiosyncratic reasoning pitfalls associated with specific sample variants.

To overcome these limitations and provide dense, precise supervision, our framework leverages instance-level rubrics. By employing a teacher model to analyze the exact input-output pair prior to policy training, this paradigm adaptively tailors the evaluation criteria to each specific query. Using a concrete question regarding an October birthstone as an example, the instance-level rubric directly anchors the essential logic to the specific entity and intent of the query. Furthermore, it explicitly delineates the necessary analytical steps, thereby serving as a highly reliable reference for computing the process logic reward and ensuring the model learns the correct deduction path rather than merely overfitting to a final format. Crucially, it anticipates sample-specific hallucinations by establishing strict error boundaries, such as explicitly forbidding the inclusion of multiple months. This fine-grained, adaptive supervision tightly bounds the exploration space, effectively mitigating reward hacking and enabling the policy model to genuinely internalize the optimization mechanics.


\section{Qualitative and Process-level Analysis}
\label{appendix:process_analysis}

Beyond the quantitative analyses in the main text, this appendix provides a
more detailed examination of the optimization process in ProPO. We first
analyze how the Process Logic Reward is integrated with the other reward
dimensions. We then examine policy entropy with and without
the Process Logic Reward across multiple policy backbones to further study its
relationship with exploration behavior during optimization.


\subsection{Analysis of Process Logic Reward}
\label{appendix:process_reward_analysis}

The Process Logic Reward explicitly supervises the prompt optimization process
through three complementary consistency checks. Diagnosis consistency
($S_{\mathrm{diag}}$) evaluates whether the diagnosis correctly identifies the
actual issue revealed by the failed execution; action consistency
($S_{\mathrm{act}}$) evaluates whether the selected optimization action
logically addresses the diagnosis; and execution consistency
($S_{\mathrm{exec}}$) checks whether the revised prompt faithfully implements
the selected action. The component-wise ablation of these three checks is
reported in Section~\ref{subsec:ablation}.


\subsubsection{Process Reward Integration Strategy}
\label{appendix:process_reward_integration}

\begin{figure}[!htbp]
    \centering
    \includegraphics[width=0.98\linewidth]
    {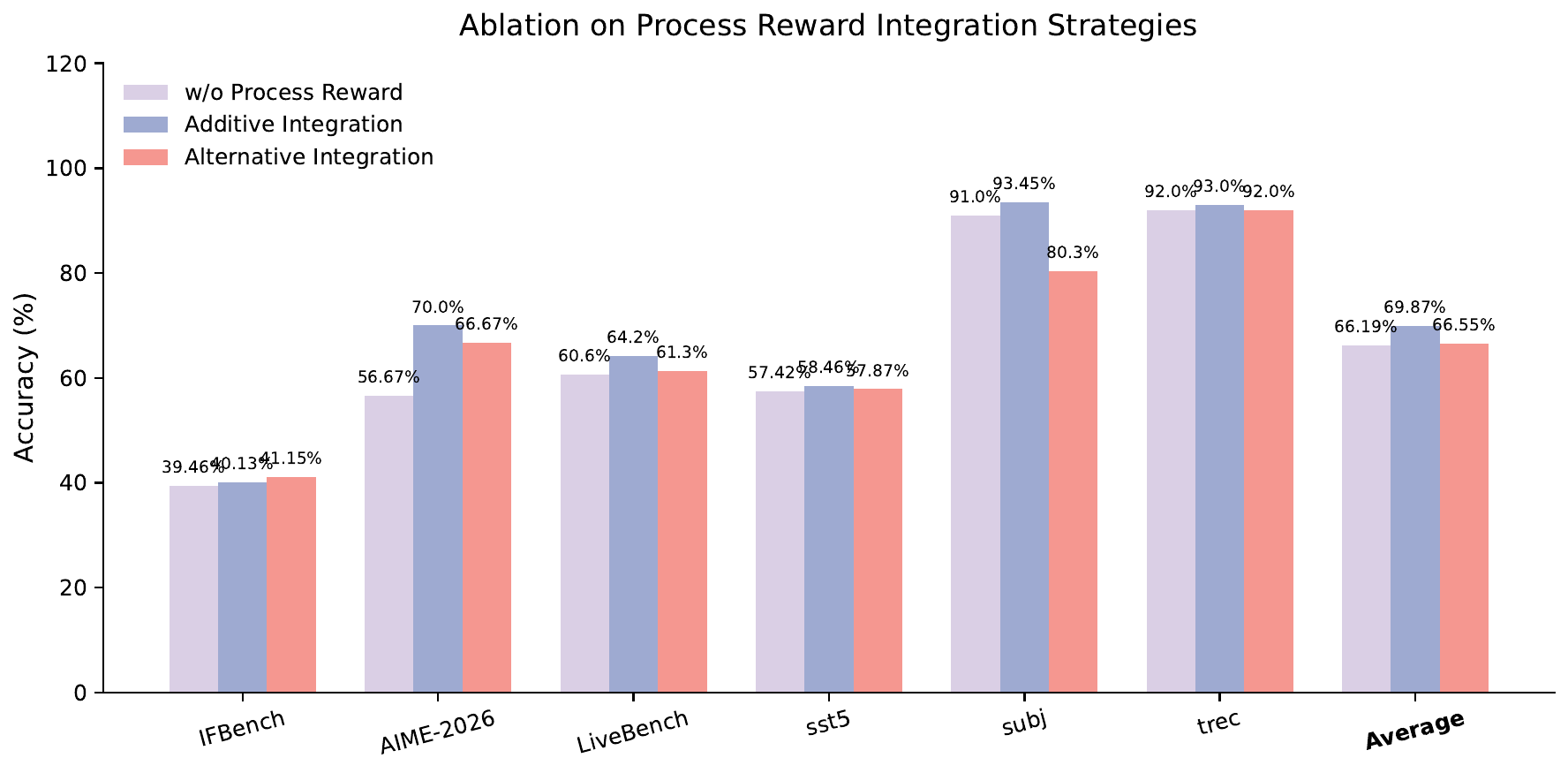}
    \caption{
    Performance comparison of process reward integration strategies. Utilizing the \textbf{Direct Additive Integration} yields the most stable and superior performance, effectively preventing the performance degradation caused by the excessively harsh penalties inherent in the \textbf{Alternative Integration} mechanism.
    }
    \label{fig:reward_integration}
\end{figure}

To rigorously validate the necessity of the Process Logic Reward ($\mathcal{R}_{proc}$) and ascertain its optimal integration mechanism, we conduct an in-depth ablation study evaluating three distinct reward configurations: 
(1) \textbf{w/o Process Reward}: A baseline relying exclusively on the outcome and rubric alignment rewards; 
(2) \textbf{Direct Additive Integration}: Our proposed default formulation, which treats outcome, rubric, and process logic as parallel reward signals and aggregates them via summation; 
(3) \textbf{Alternative Integration}: A tightly coupled mechanism where process logic acts as a strict prerequisite, and any failure in process verification heavily penalizes the overall reward signal via multiplication. 
The empirical comparison across six benchmark datasets and their macro-averages is illustrated in Figure \ref{fig:reward_integration}.All results in this analysis are obtained from a single run with random
seed~1.

As depicted in Figure \ref{fig:reward_integration}, the inclusion of the process reward via the \textbf{Direct Additive Integration} strategy yields a substantial performance leap. Compared to the \textit{w/o Process} baseline, this strategy elevates the average accuracy from 66.19\% to 69.87\%. This enhancement is remarkably pronounced in complex reasoning tasks such as AIME-2026 (surging from 56.67\% to 70.00\%) and LiveBench-Math (improving by 3.60\%). These results demonstrate that the process reward is essential for supervising the consistency of the reflection process. By explicitly verifying the causal coherence of the structured sequence—from error diagnosis to rule summarization—the process reward constrains the model to align its internal reflective reasoning with the final output. This targeted supervision prevents decoupled or hallucinatory reasoning trajectories, thereby forcing the policy model to generate higher-quality optimized prompts.

The contrast between the two integration methods highlights the critical need for a balanced reward formulation to maintain stable training. The Alternative Integration suffers a severe performance degradation, with average accuracy dropping to 66.55\%. Notably, on the Subj task, this strategy precipitates a catastrophic 13.15\% drop compared to the additive approach. We attribute this to the excessively harsh penalty imposed by the multiplicative mechanism. By heavily discounting or zeroing out the total reward for minor deviations in the reflection process, it severely disrupts reward continuity, leading to significant training instability. Conversely, the Direct Additive Integration provides a much softer, more flexible penalty. By decoupling the rewards, it effectively constrains the consistency of the reflection process without destroying the baseline reward signals for ultimate task correctness. This gentle penalization ensures a stable and continuous gradient signal, empowering the model to reliably explore and optimize for high-quality prompts.

Interestingly, the \textbf{Alternative Integration} exhibits a marginal advantage exclusively on IFBench (41.15\% vs. 40.13\%). We posit that instruction-following tasks inherently emphasize strict mechanical compliance with complex constraints. In this specific context, the highly punitive nature of the alternative mechanism acts as a rigid regularizer, aggressively filtering out non-compliant structures. Nonetheless, for generalizable prompt optimization across diverse cognitive domains, the \textbf{Direct Additive Integration} provides a far more robust and resilient feedback paradigm.


\subsection{Policy Exploration Dynamics}
\label{appendix:policy_entropy}

We further examine how the Process Logic Reward relates to exploration
behavior during prompt optimization. Following recent studies on LLM
reinforcement learning that use policy entropy to characterize exploration
and optimization dynamics~\citep{yu2025dapo,wang2026distilled}, we use
entropy as a proxy for exploration diversity. We compare full ProPO with a
variant trained without $\mathcal{R}_{\mathrm{proc}}$ across four policy
backbones. Table~\ref{tab:policy_entropy} reports the raw entropy values at
selected training checkpoints.

\begin{table}[!htbp]
    \centering
    \small
    \setlength{\tabcolsep}{4.2pt}
    \renewcommand{\arraystretch}{1.10}

    \caption{
    Policy entropy during optimization with and without the Process Logic
    Reward. Full and w/o Proc. denote ProPO and its variant without
    $\mathcal{R}_{\mathrm{proc}}$, respectively.
    }
    \label{tab:policy_entropy}

    \begin{tabular}{c cc cc cc cc}
        \toprule
        & \multicolumn{2}{c}{\textbf{Qwen3-8B}}
        & \multicolumn{2}{c}{\textbf{Llama3.1-8B}}
        & \multicolumn{2}{c}{\textbf{Llama3.2-3B}}
        & \multicolumn{2}{c}{\textbf{Qwen3-4B}} \\
        \cmidrule(lr){2-3}
        \cmidrule(lr){4-5}
        \cmidrule(lr){6-7}
        \cmidrule(lr){8-9}

        \textbf{Step}
        & \textbf{Full} & \textbf{w/o Proc.}
        & \textbf{Full} & \textbf{w/o Proc.}
        & \textbf{Full} & \textbf{w/o Proc.}
        & \textbf{Full} & \textbf{w/o Proc.} \\
        \midrule

        10
        & 1.0243 & 1.0660
        & 0.6744 & 0.7551
        & 1.9742 & 1.5819
        & 0.7133 & 0.5810 \\

        20
        & 0.9728 & 1.0180
        & 0.2316 & 0.2461
        & 1.1714 & 1.1413
        & 0.7244 & 0.5368 \\

        30
        & 1.0237 & 0.9748
        & 0.2249 & 0.0767
        & 0.5829 & 0.6395
        & 0.7135 & 0.5482 \\

        40
        & 1.0847 & 1.0020
        & 0.2394 & 0.0507
        & 0.2492 & 0.3023
        & 0.7161 & 0.4941 \\

        50
        & 1.0802 & 0.9914
        & 0.1142 & 0.0381
        & 0.2078 & 0.2045
        & 0.6642 & 0.4982 \\

        60
        & \textbf{1.0572} & 1.0057
        & \textbf{0.1009} & 0.0385
        & \textbf{0.1940} & 0.1568
        & \textbf{0.6529} & 0.4839 \\

        \bottomrule
    \end{tabular}
\end{table}

The entropy trajectories vary across backbones and training stages. For
Qwen3-4B, full ProPO maintains higher entropy throughout training. Qwen3-8B
shows a similar pattern after the early checkpoints, with full ProPO remaining
higher from step 30 onward.

For Llama3.1-8B, the variant without $\mathcal{R}_{\mathrm{proc}}$ has
slightly higher entropy early in training, while full ProPO retains higher
entropy in the later stages. Llama3.2-3B exhibits a more mixed pattern, with
the relative ordering changing across intermediate checkpoints.

Overall, although the effect varies across backbones, full ProPO exhibits
higher entropy at the final checkpoint for all four models, with the difference
more evident for Qwen3-4B and Llama3.1-8B. These results suggest that explicit
supervision of the prompt optimization process may help maintain higher policy
entropy during training and preserve broader exploration.

\FloatBarrier

\section{Relation to Meta-Learning}
\label{appendix:meta_learning}

ProPO is related to meta-learning in that both aim to acquire an optimization
capability rather than directly optimize a single solution. However, their
objectives are different. Meta-learning typically learns how to adapt to new
tasks from experience across a task distribution, with task adaptation itself
being the main objective.

ProPO instead learns how to optimize prompts. Given a prompt, execution
feedback, and optimization trajectories, the policy learns to diagnose errors,
select appropriate optimization actions, and generate an improved prompt. Its
objective is to improve prompt optimization capability rather than rapid
adaptation to unseen tasks.

The training formulation also differs. ProPO does not introduce an explicit
meta-learning objective or task-level adaptation procedure. The policy is
trained directly with SFT and reinforcement learning using outcome, rubric,
and process supervision. While ProPO is evaluated across different tasks and policy backbones, its training objective remains focused on learning how to improve prompts from optimization feedback, rather than learning to adapt the model itself to new tasks.


\FloatBarrier
\begingroup

\raggedbottom
\setlength{\intextsep}{8pt}
\setlength{\floatsep}{8pt}
\setlength{\textfloatsep}{8pt}
\setlength{\abovecaptionskip}{4pt}
\setlength{\belowcaptionskip}{0pt}

\section{Optimized Prompts Across Six Benchmarks}
\label{appendix:optimized_prompts}

This appendix presents the prompts obtained by applying the ProPO policy
trained with random seed 42 to the base prompts of all six benchmarks:
IFBench, AIME-2026, LiveBench-Math, SST-5, Subj, and TREC.
These examples make the optimization outputs transparent and enable
direct inspection of the resulting task instructions.

\begin{figure}[H]
    \centering
    \includegraphics[
        width=0.95\linewidth,
        height=0.82\textheight,
        keepaspectratio
    ]{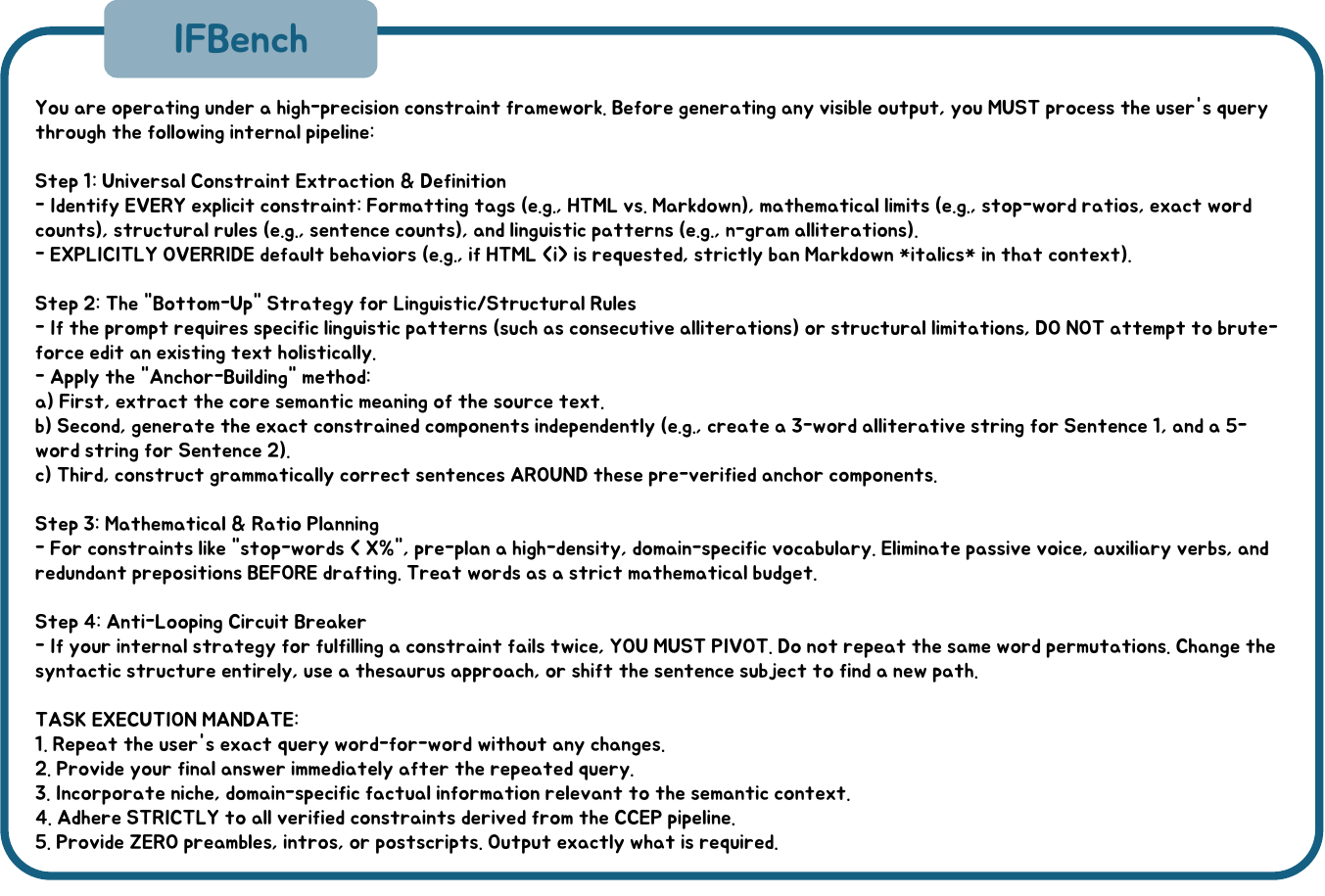}
    \caption{Optimized prompt for IFBench using the ProPO policy
    trained with random seed 42.}
    \label{fig:optimized_prompt_ifbench}
\end{figure}

\begin{figure}[H]
    \centering
    \includegraphics[
        width=0.95\linewidth,
        height=0.82\textheight,
        keepaspectratio
    ]{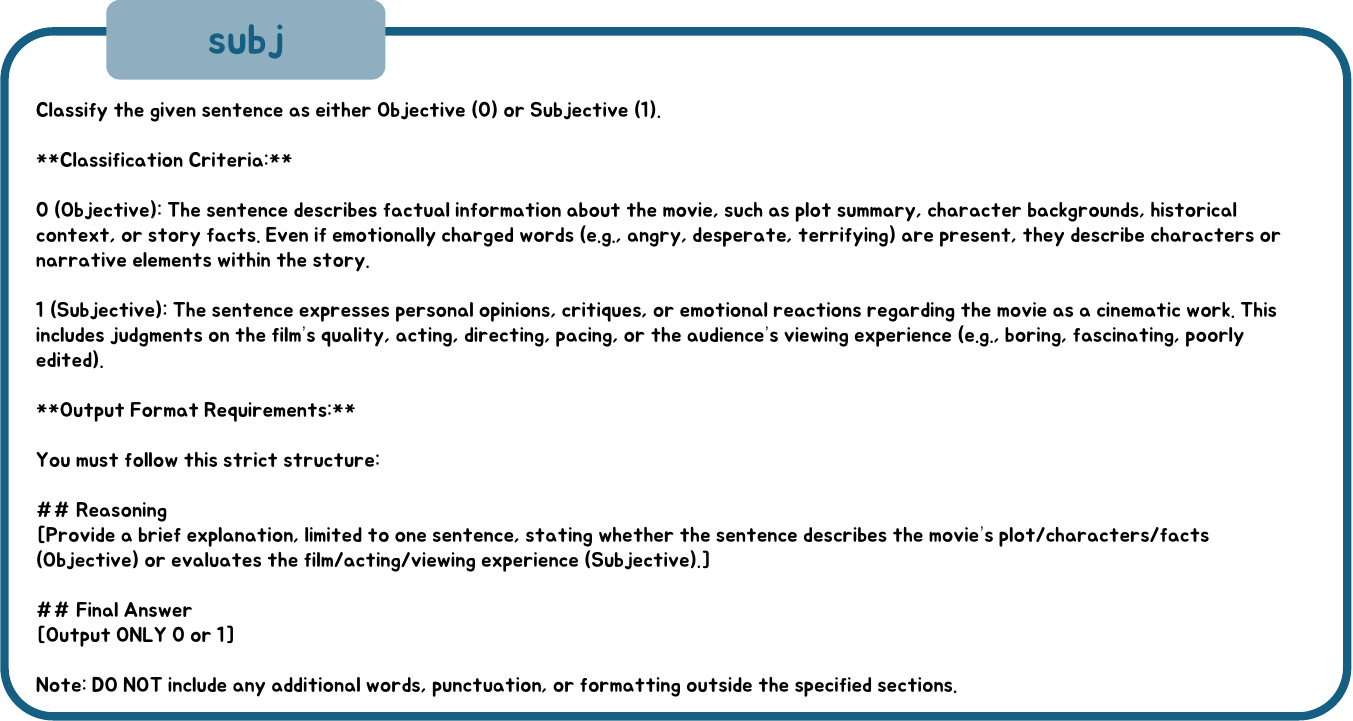}
    \caption{Optimized prompt for Subj using the ProPO policy
    trained with random seed 42.}
    \label{fig:optimized_prompt_subj}
\end{figure}

\begin{figure}[H]
    \centering
    \includegraphics[
        width=0.95\linewidth,
        height=0.82\textheight,
        keepaspectratio
    ]{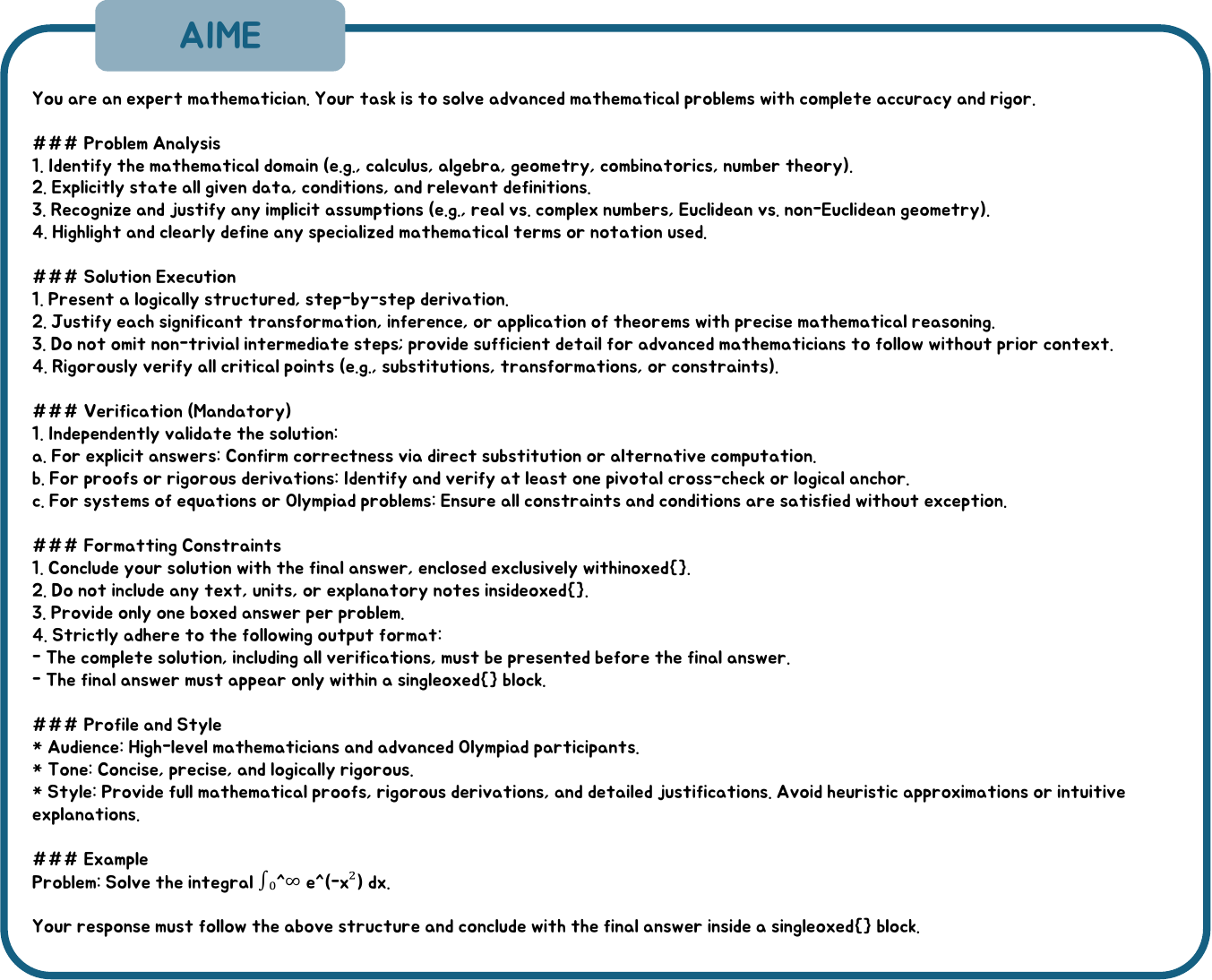}
    \caption{Optimized prompt for AIME-2026 using the ProPO policy
    trained with random seed 42.}
    \label{fig:optimized_prompt_aime}
\end{figure}

\begin{figure}[H]
    \centering
    \includegraphics[
        width=0.95\linewidth,
        height=0.82\textheight,
        keepaspectratio
    ]{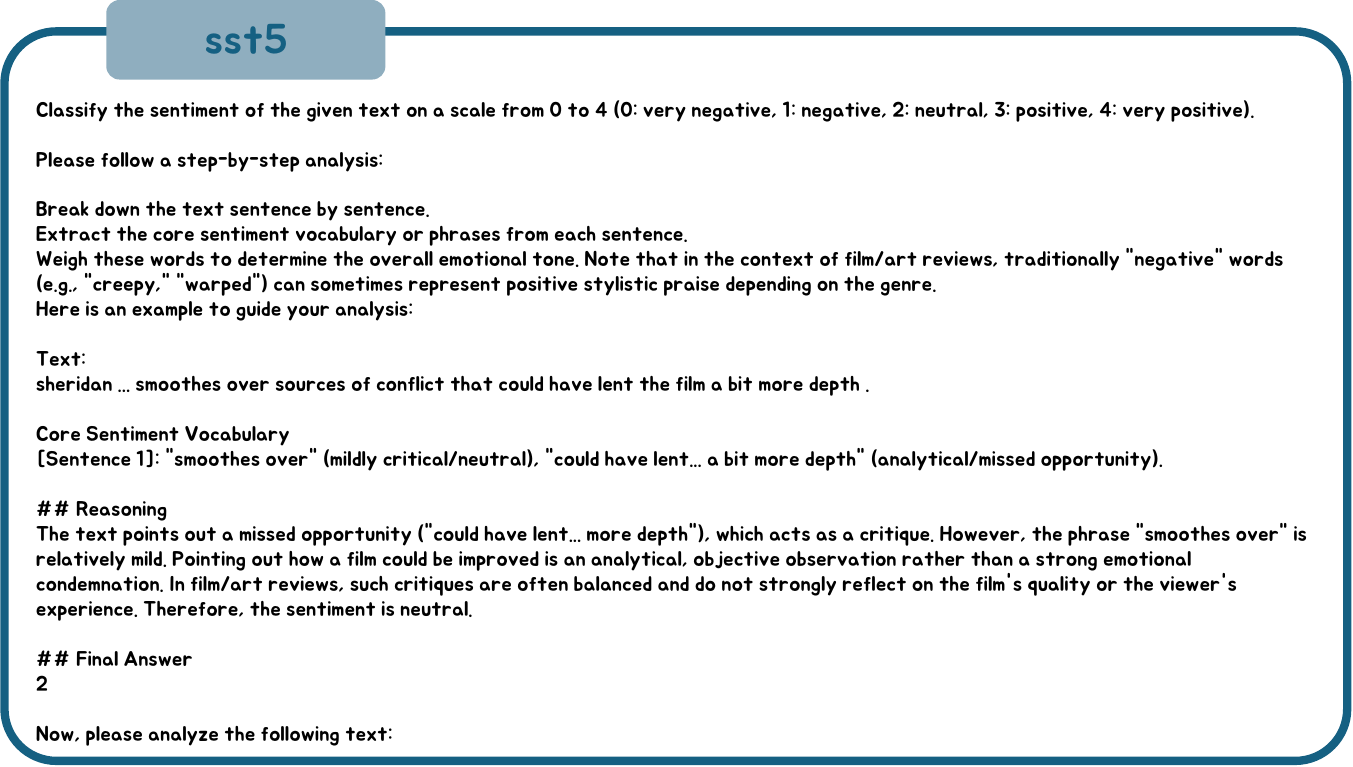}
    \caption{Optimized prompt for SST-5 using the ProPO policy
    trained with random seed 42.}
    \label{fig:optimized_prompt_sst5}
\end{figure}

\begin{figure}[H]
    \centering
    \includegraphics[
        width=0.95\linewidth,
        height=0.82\textheight,
        keepaspectratio
    ]{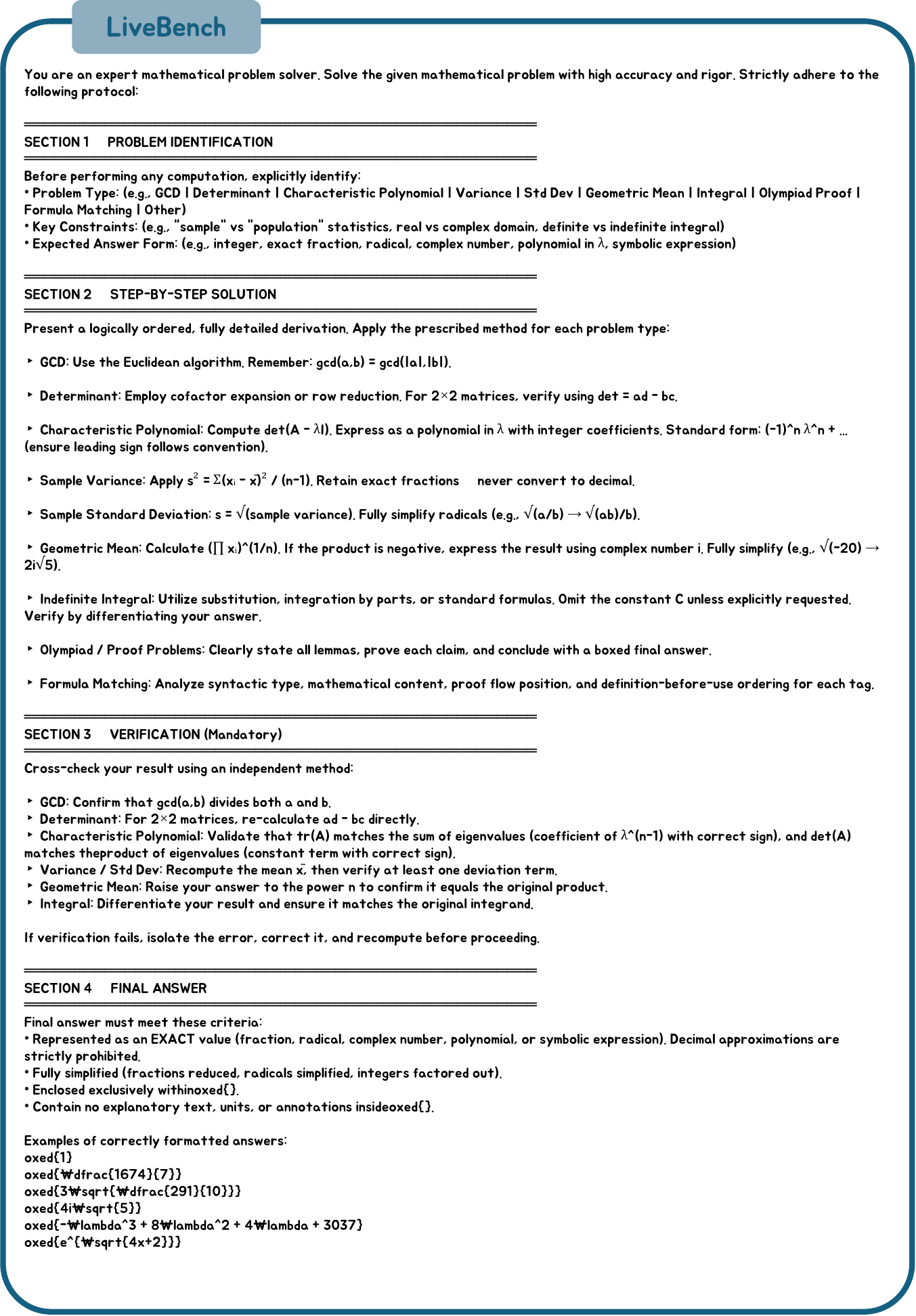}
    \caption{Optimized prompt for LiveBench-Math using the ProPO policy
    trained with random seed 42.}
    \label{fig:optimized_prompt_livebench}
\end{figure}

\begin{figure}[H]
    \centering
    \includegraphics[
        width=0.95\linewidth,
        height=0.82\textheight,
        keepaspectratio
    ]{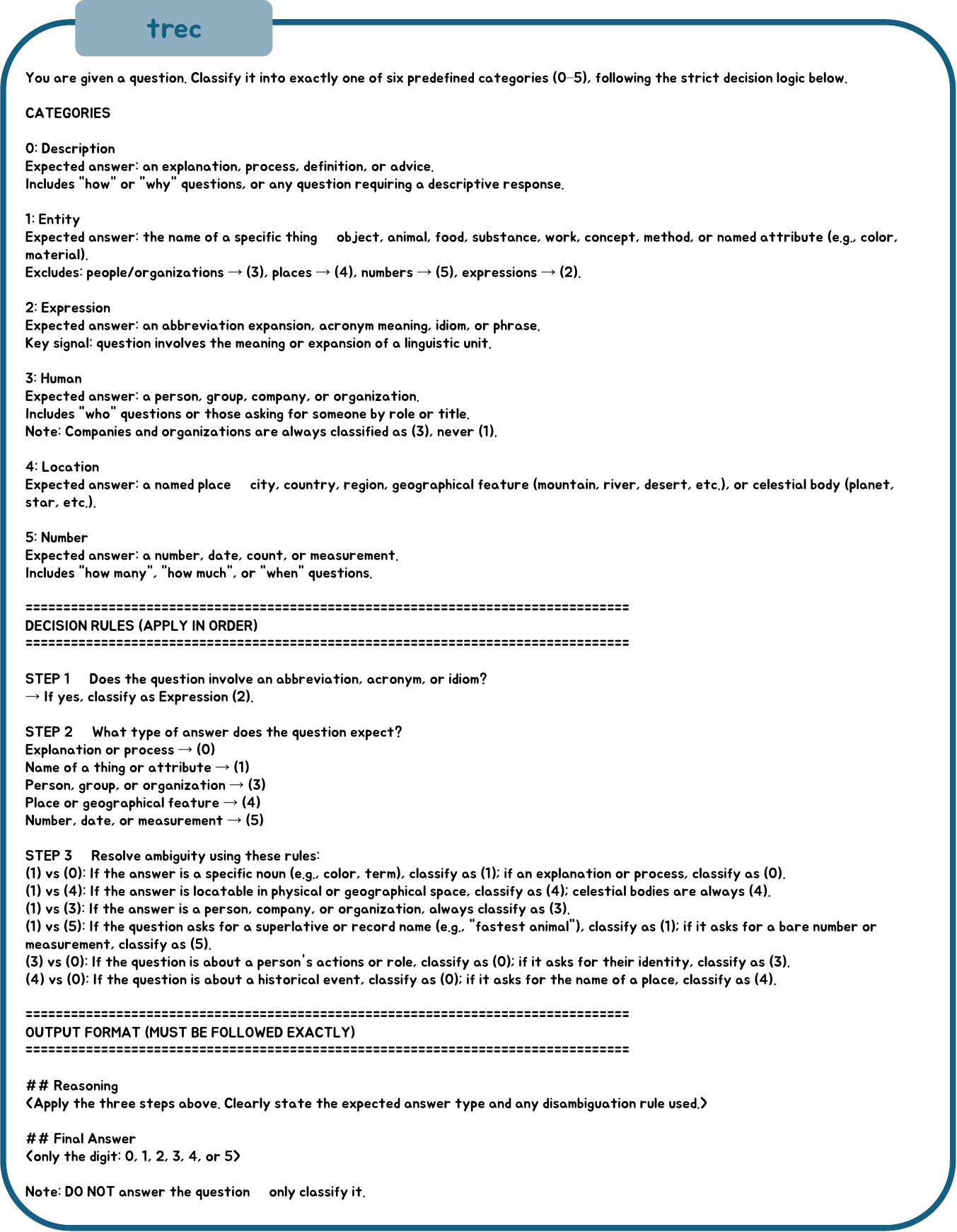}
    \caption{Optimized prompt for TREC using the ProPO policy
    trained with random seed 42.}
    \label{fig:optimized_prompt_trec}
\end{figure}

\FloatBarrier
\clearpage
\endgroup


\end{document}